%% file: main.tex
\pdfoutput=1

\documentclass[10pt,twocolumn,letterpaper]{article}

\usepackage[pagenumbers]{cvpr} %

\input{preamble}

\definecolor{cvprblue}{rgb}{0.21,0.49,0.74}
\usepackage[pagebackref,breaklinks,colorlinks,allcolors=cvprblue]{hyperref}

\def\confName{CVPR}
\def\confYear{2027}

\title{TARS: Transferable Assembly of Reusable Subtasks via Reinforcement Learning}

\author{
Namgi Kim$^{1,}$\thanks{Equal contribution.} \quad
Sungsu Hur$^{1,}$\footnotemark[1] \quad
Jinyoung Choi$^{1}$ \quad
Dongwan Kim$^{2,3}$ \quad
Bohyung Han$^{1,2}$ \\
{\small $^{1}$IPAI, Seoul National University \qquad $^{2}$ECE, Seoul National University \qquad $^{3}$Holiday Robotics} \\
{\tt\small \{rlaskarl77, sshuh1215, jychoi999, dongwan123, bhhan\}@snu.ac.kr}
}

\begin{document}
\maketitle
\input{sec/0_abstract}

\input{sec/1_intro}
\input{sec/2_related}
\input{sec/3_method}
\input{sec/4_experiments}
\input{sec/5_conclusion}

\clearpage
{
    \small
    \bibliographystyle{ieeenat_fullname}
    \bibliography{main}
}

\clearpage
\input{sec/X_suppl}

\end{document}

%% file: preamble.tex
\usepackage{multirow}
\usepackage{dsfont}
\usepackage{colortbl}
\usepackage{placeins}
\usepackage[most]{tcolorbox}
\usepackage{cuted}
\usepackage{graphicx}
\usepackage{epstopdf}

\newtcolorbox{promptbox}[1][]{
    breakable,
    colback=black!5!white,
    colframe=black!75!black,
    fonttitle=\bfseries,
    sharp corners,
    title=\texttt{Prompt},
    #1
}

%% file: sec/0_abstract.tex
\begin{strip}
    \centering
    \vspace{-14mm}
    \includegraphics[width=\textwidth]{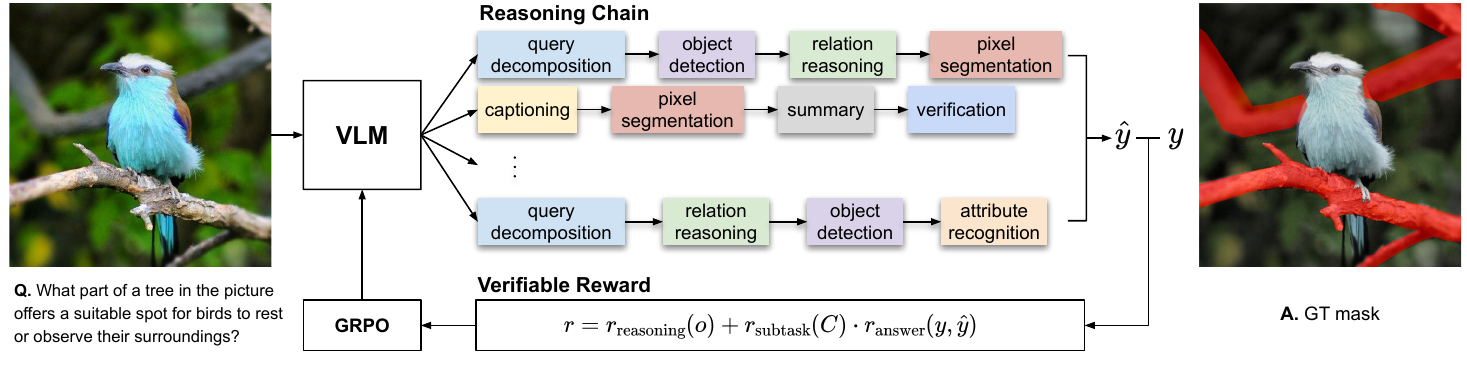}
    \vspace{-6mm}
    \captionof{figure}{Overview of TARS (Transferable Assembly of Reusable Subtasks). Given an image and a textual query, the model produces a reasoning chain composed of subtasks drawn from a predefined library. TARS trains the model to assemble these subtasks for target tasks with a new compositional structure. The reward couples final-answer accuracy with the structural format of the subtask outputs, guiding the model to learn a transferable assembly policy.}
    \label{fig:architecture}
\end{strip}

\begin{abstract}
We introduce TARS (Transferable Assembly of Reusable Subtasks), a reinforcement learning-based approach that enables Vision-Language Models (VLMs) to solve complex problems by dynamically assembling sequences of reusable, format-verifiable subtasks. 
To address the scarcity of supervisory signals for intermediate steps, which is the core challenge in compositional reasoning, TARS employs a composite reward function that couples final-answer accuracy with the structural adherence of intermediate subtask outputs. 
This design encourages the model to decompose complex problems into parsed, format-compliant segments, effectively turning reasoning into an automatically checkable process without requiring costly human-annotated traces or external semantic verifiers. 
We evaluate cross-task transfer performance across segmentation, counting, and spatial VQA benchmarks. 
Our results across multiple training seeds and two VLM backbones demonstrate that TARS achieves superior transfer proficiency compared to supervised fine-tuning and free-form reasoning RL.
These findings suggest that learning to assemble typed, verifiable subtasks is an effective strategy for improving cross-task transfer in VLMs.
\end{abstract}

%% file: sec/1_intro.tex
\section{Introduction}

Research into universal, general-purpose Vision-Language Models (VLMs) has witnessed remarkable progress, largely driven by scaling up models and training data~\citep{achiam2023gpt, team2023gemini}.
{While task-specific fine-tuning remains a prevalent paradigm, it incurs additional computational costs and data-labeling demands for each new application.}
More critically, this paradigm often yields narrowly specialized models that lack versatility: 
improving one task can distort pretrained capabilities~\citep{zhai2024investigating}, 
and the learned behavior may fail to transfer when a target task requires the same visual operations in a different composition~\citep{zamir2018taskonomy}.

Many vision-language tasks, though treated as distinct problems, can be decomposed into a sequence of common subtasks.
For instance, referring segmentation (e.g., \textit{``find the person wearing a red shirt''}) and object counting (e.g., \textit{``count vehicles in the parking lot''}) both rely on fundamental visual capabilities such as object detection and attribute recognition.
Prior works~\citep{andreas2016neural, gupta2023visual} have demonstrated that explicit composition of primitive operations can improve transfer when tasks share underlying operations.
From these insights, we posit that a VLM can learn an assembly policy over reusable subtasks from one source task, and then apply that policy to target tasks that demand new compositions of the same operations.

The core challenge in enabling Vision-Language Models (VLMs) to perform compositional reasoning lies in the difficulty of acquiring effective supervisory signals for intermediate steps. 
Two dominant paradigms, supervised fine-tuning (SFT) and reinforcement learning (RL), both fail to balance between supervision costs and learning signal density. 
Expert reasoning demonstrations provide SFT with explicit intermediate guidance,
yet this comes at the cost of preparing supervision and biases learning toward the demonstration experts, 
which can potentially hinder the discovery of novel strategies~\citep{zelikman2022star}.
Conversely, while RL sidesteps the need for full process supervision by learning from final outcomes~\citep{pan2025medvlm,liu2025seg}, it suffers from the credit assignment problem---where sparse success signals provide insufficient evidence regarding which specific intermediate actions contributed to the final result~\citep{lightman2023let, uesato2022solving}. 
Although relying on external verifiers can mitigate these issues, it introduces substantial computational overhead. This creates a clear need for a learning framework that guides structured reasoning without requiring exhaustive process supervision or suffering from the inefficiencies of sparse, outcome-based rewards.

To overcome these challenges, we introduce TARS (Transferable Assembly of Reusable Subtasks), a framework that enables VLMs to solve complex problems by decomposing them into a sequence of typed, format-verifiable subtask outputs. 
Rather than relying on direct process supervision, we predefine a library of reusable subtasks and their corresponding output formats. 
This library exposes common visual operations as discrete intermediate steps, rendering reasoning traces inherently parseable. 
By casting complex reasoning into a structured assembly of these typed subtasks, TARS allows the model to learn the compositional logic required for problem-solving while treating visual operations as fundamental, reusable building blocks.

Building on the insight that structural guidance enhances reasoning reliability~\citep{wen2025reinforcement,guo2025deepseek}, TARS employs a composite reward function to provide automatic feedback without external semantic verifiers. 
This function couples final-answer accuracy with the structural adherence of subtask outputs, providing a fine-grained learning signal for the model to effectively select and recombine visual operations. 
We train the model using Group Relative Policy Optimization (GRPO)~\citep{shao2024deepseekmath} to generate these structured reasoning chains. 
This approach avoids the need for costly human-annotated trajectories and external semantic verifiers, enabling the model to learn efficient problem-solving strategies through output-level reinforcement learning.

We demonstrate the effectiveness of our method through extensive task-transfer experiments. 
Models trained exclusively on referring segmentation (RefCOCOg~\citep{yu2016modeling}) achieve robust zero-shot transfer to object counting benchmarks (CountBench~\citep{paiss2023teaching}), while those trained on counting (PixMo-Point~\citep{deitke2025molmo}) successfully generalize their acquired knowledge to complex segmentation tasks (ReasonSeg~\citep{lai2024lisa}), outperforming free-form reasoning RL in both directions.
To specifically probe compositional counting transfer, we introduce ReasonCount, a diagnostic benchmark comprising arithmetic and referring counting questions. 
Furthermore, we evaluate the learned assembly policy on spatial VQA benchmarks (EgoOrientBench~\citep{jung2025isright}, V*Bench~\citep{wu2024v})---tasks requiring grounding, relational reasoning, and visual search operations that significantly diverge from the source task supervision.

Our contributions are twofold:
(1) We introduce TARS, a structured RL-based approach for compositional VLM transfer, which utilizes a library of typed, rewardable subtasks to enable flexible problem decomposition; and
(2) We design a novel composite reward function that facilitates the learning of subtask assembly by coupling final-answer accuracy with the structural adherence of intermediate outputs.
{By learning typed subtask assemblies, TARS outperforms matched free-form reasoning RL in cross-task transfer across the two backbones, while maintaining competitive source task performance.}

%% file: sec/2_related.tex
\section{Related Work}\label{sec:related}

\subsection{Cross-task Transfer in VLMs}

While the dominant pre-training and fine-tuning paradigm for vision-language models yields strong in-domain performance~\citep{liu2023visual, tu2024towards}, 
it often fails to transfer learned capabilities across task boundaries~\citep{wortsman2022robust,kumar2022fine}.
Previous approaches either require access to multiple tasks~\citep{lu2023unified,dai2023instructblip,li2024llava} or adapt via prompts and adapters \citep{yu2023task,sung2022vl,gao2024clip,yang2024mma,zhang2024llama}, but both still struggle with zero-shot transfer to structurally different tasks.

These limitations stem from structural disparities between tasks~\citep{zamir2018taskonomy,dwivedi2019representation}. 
However, recent findings~\citep{gupta2023visual,suris2023vipergpt} suggest that diverse vision tasks can be resolved through the assembly of common underlying sub-procedures. 
This motivates redefining cross-task transfer as the recomposition of shared sub-unit capabilities rather than the adaptation of task-specific models.
\begin{table*}[t]
    \centering
    \caption{Reusable subtask library. Each subtask targets a distinct component and enforces a JSON output structure for format-based verification, allowing for flexible assembly in problem-solving. The full JSON schemas are provided in the supplementary material.}
    \label{tab:subtask_library}
  \renewcommand{\arraystretch}{1.}
    \setlength{\tabcolsep}{4mm}
    \resizebox{\textwidth}{!}{
        \begin{tabular}{p{0.24\textwidth}|p{0.36\textwidth}|p{0.38\textwidth}}
            \toprule
            Group & Subtasks & Role \\
            \midrule
            Scene-level understanding &  captioning, object counting &  Capture global scene context, image-level descriptions, and aggregate count information. \\
            \midrule
            Object-level understanding & attribute recognition, relation reasoning & Identify object-level attributes and relations that connect a query to visual entities. \\
            \midrule
            Object grounding & object detection, pixel segmentation & Localize candidate objects for segmentation, counting, and spatial reasoning. \\
            \midrule
            Reasoning control &  query decomposition, verification, summary &  Plan, check, and summarize a reasoning chain. \\
            \bottomrule
        \end{tabular}
    }
 \end{table*}

\subsection{Compositional Reasoning}

In the vision-language domain, neural module networks \citep{andreas2016neural,gupta2020neural} pioneered the idea of composing specialized modules for different subtasks.
Recently, Chain-of-Thought (CoT) methods \citep{wei2022chain,magister2023teaching} have shown that explicit step-by-step reasoning improves performance on complex tasks, and this has been further extended to multimodal inputs such as Visual CoT~\citep{zhang2024multimodal,lu2022learn,shao2024visual}.
Applications to vision-centric tasks~\citep{liu2024chain,sun2025visual} showed remarkable performance by successfully decomposing complex vision tasks into small subtasks.

Another line of work trains VLMs via RL to invoke external visual tools or pixel-space operations during reasoning \citep{su2025openthinkimg, zheng2026deepeyes, su2025pixel}.
However, these approaches still require massive amounts of supervision to learn the compositional reasoning process.
Note that the proposed approach learns to assemble subtasks through reinforcement learning, 
requiring neither explicit decomposition labels nor external execution of intermediate subtasks.

\subsection{Reinforcement Learning for VLMs}

Reinforcement learning offers a promising alternative to supervised fine-tuning by allowing models to learn from reward signals rather than explicit labels.
Recent advances in RL for large models, including RLHF~\citep{ouyang2022training} and DPO~\citep{rafailov2023direct}, have made RL training more stable and efficient.
Notably, GRPO and its variants~\citep{yu2025dapo,liu2025understanding} show remarkable improvements using verifiable rewards, which do not require direct supervision for the intermediate reasoning steps.
This paradigm has been adapted to vision-language tasks, where rule-based rewards are defined on detection or classification outputs ~\citep{liu2025visual,shen2025vlm}.
However, one of the key limitations of these RL methods is the sparsity of reward signals~\citep{shao2024deepseekmath}.
This credit assignment problem is commonly mitigated either by training a process reward model to score intermediate steps ~\citep{lightman2023let,uesato2022solving, wang2025visualprm, zhang2026gm}, or by optimizing reasoning trajectories at the step level with constructed preferences or estimated step rewards~\citep{lai2024step, zhang2025r1}.
Both provide denser feedback, but incur additional costs for training and evaluating a scoring model or preparing step-level supervision.
{TARS couples deterministic format feedback on typed subtask outputs with final-answer accuracy, 
training the model to assemble reusable visual operations for cross-task transfer without step-level annotations or a learned semantic verifier.}

%% file: sec/3_method.tex
\section{Methodology}
\label{sec:method}

We propose TARS, a novel framework that trains the model to solve problems by assembling typed, reusable subtasks, thereby enabling effective cross-task transfer with shared underlying visual operations.
To demonstrate this capability, we focus on two different vision tasks: referring segmentation and object counting.
For this, we identify common subtasks underlying vision-language problems and fine-tune a model using GRPO.

As illustrated in Figure~\ref{fig:architecture}, given an image $I$ and a textual query $Q$, the model generates the output $o$.
The output consists of a reasoning chain $C = \{s_1, s_2, ..., s_N\}$ with $N$ subtask outputs, followed by a final prediction $\hat{y}$.
The entire process is trained end-to-end by maximizing the total reward for its generated outputs.
First, we detail our subtask decomposition approach in Section~\ref{sec:subtask_library}.
Then we briefly introduce the GRPO training framework in Section~\ref{sec:grpo}.
Finally, we present the reward function that enables the model to learn this decomposition in Section~\ref{sec:reward_design}.

\subsection{Subtask Library Design}
\label{sec:subtask_library}

Our core idea is to guide the model to learn an assembly policy without explicit supervision for the decomposition itself.
We achieve this by training the model to generate a reasoning chain $C$ as a sequence of structured, format-verifiable subtask outputs, which are then used to produce a final prediction $\hat{y}$.
Given an image $I$ and query $Q$, the model generates the reasoning chain by sequentially producing outputs for a series of subtasks $s_i$.
The generation process is factorized as
\begin{equation} 
    p(\hat{y}, C|Q, I) = p(\hat{y}|Q, I, C) \prod_{i=1}^{N} p(s_i | Q, I, s_{1:i-1}),
    \label{eq:factorization}
\end{equation}
where each $s_i$ is a textual output corresponding to a subtask from a predefined library of subtasks.

Table~\ref{tab:subtask_library} summarizes the library.
We group the library by the abstraction level of the visual operation: scene-level understanding captures global descriptions and aggregate counts, object-level understanding captures attributes and relations among entities, object grounding covers low-level localization and segmentation, and reasoning control handles planning, verification, and summary steps.
This hierarchy separates what visual evidence is extracted from how the reasoning chain is organized.
Our library encompasses fundamental subtasks underlying common vision-language tasks, each with a strict JSON schema enabling automatic validation without manual annotation of reasoning chains.
Recognizing that VLMs are pretrained to generate structured output, we align our subtask formulation with these structures to effectively exploit their inherent capabilities.
 
{Learning to assemble these typed subtasks under the composite reward enables cross-task transfer, 
allowing knowledge acquired on one task to be applied to target tasks that require different compositions of the same visual operations.}

\subsection{GRPO Training Framework}
\label{sec:grpo}

We employ Group Relative Policy Optimization (GRPO) to fine-tune our policy model $\pi_{\theta}$.
For each input $(I, Q)$, GRPO samples a group of $G$ outputs $\{o_1, ..., o_G\}$ from the policy.
The reward function, which we will detail later, provides a scalar reward $r_i$ for each output $o_i$.
The core of GRPO lies in its advantage estimation.
Instead of a learned value function, it uses the statistics of the sampled group to calculate the advantage $A_i$: 
\begin{equation} 
    A_i = \frac{r_i - \textrm{mean}(\{r_j\}_{j=1}^G)}{\textrm{std}(\{r_j\}_{j=1}^G)}.
    \label{eq:normalized_reward}
\end{equation} 
The policy is then updated by maximizing a clipped surrogate objective, similar to PPO, using this advantage.
The full objective function, which includes a KL divergence penalty against a reference policy ($\pi_{\textrm{ref}}$) to prevent over-optimization, follows the standard formulation presented by \citet{shao2024deepseekmath}.
As we do not perform task-specific supervised fine-tuning, we set $\pi_{\textrm{ref}}$ to be the initial policy $\pi_{\theta_\textrm{init}}$ from the weights of the pretrained model.

\subsection{Composite Reward Function}
\label{sec:reward_design}

The model learns to produce meaningful decompositions through a composite reward that combines answer accuracy with output-level structured feedback over format-verifiable subtasks.
For a generated output $o = (C, \hat{y})$ and the ground-truth answer $y$, 
the reward is defined as
\begin{equation}
    r = r_{\text{reasoning}}(o) + r_{\text{subtask}}(C) \cdot r_{\text{answer}}(y, \hat{y}).
    \label{eq:total_reward}
\end{equation}

\paragraph{Reasoning format reward.}
The reasoning format reward $r_{\text{reasoning}}$ ensures proper output structure through binary verification. 
It checks whether the final answer follows the required task-specific format within designated answer tags, 
and whether the reasoning process contains properly structured subtask executions within thinking tags. 
This provides immediate structural feedback without requiring external evaluation.

\paragraph{Subtask format reward.}
The subtask format reward, denoted by $r_{\text{subtask}}$, evaluates structural correctness and diversity of the generated subtasks:
\begin{equation}
    r_{\text{subtask}} = \left( \frac{N_{\text{valid}}}{N} \right) \times \underbrace{\left( 1 - \alpha^{N_{\text{valid}}} \right)}_{\text{Exploration Bonus}} \times \underbrace{\left( \beta^{N_{\text{repeated}}} \right)}_{\text{Repetition Penalty}},
    \label{eq:subtask_reward}
\end{equation}
where $N$ is the total number of generated subtasks, 
$N_{\text{valid}}$ is the number that are correctly formatted, 
and $N_{\text{repeated}}$ is the number of subsequently repeated subtasks.
The term $\frac{N_{\text{valid}}}{N}$ ensures that only properly formatted subtasks contribute to the reward.
The exploration bonus term $(1 - \alpha^{N_{\text{valid}}})$ creates an exponential reward structure that increasingly benefits models using more valid subtasks. 
This exponential structure provides diminishing returns as more subtasks are used, preventing the model from generating arbitrarily long reasoning chains while still facilitating meaningful task decomposition. 
Specifically, the reward increases rapidly for the first few valid subtasks but saturates as $N_{\text{valid}}$ grows larger, balancing between thorough task decomposition and concise reasoning.
The repetition penalty $\beta^{N_{\text{repeated}}}$ discounts the excessive reuse of identical subtasks.  
Together, these components promote reasoning chains that are both structurally correct and strategically diverse, enabling the model to develop flexible problem-solving approaches rather than rigid, repetitive patterns.

\paragraph{Answer accuracy reward.}
The answer reward $r_{\text{answer}}$ scores the final prediction against the ground truth and is task-specific. 
For referring segmentation, the model predicts a bounding box and a point for the target, and $r_{\text{answer}}$ averages three signals: bounding-box IoU, corner-localization accuracy, and point-localization accuracy. 
For counting, the model predicts the object count and the per-instance points, and $r_{\text{answer}}$ averages exact-count correctness with point-localization accuracy.
The full details of rewards are provided in the supplementary material.
Multiplying the subtask reward by task performance ensures that diverse, well-structured reasoning is rewarded only when it leads to the correct answer.

This composite reward design is crucial as it creates a balanced learning signal.
It simultaneously pushes the model to generate a correct final answer while also guiding it to produce a well-structured and format-verifiable reasoning process.
This coupling discourages purely format-driven or answer-only shortcuts, encouraging the model to learn reusable subtask assemblies that support successful task solving.

%% file: sec/4_experiments.tex
\section{Experiments}
\label{sec:exp}

We evaluate whether learning to assemble subtasks enables a VLM trained on one task to transfer to other tasks with shared underlying subtasks.

\subsection{Experimental Setup}

\subsubsection{Training tasks}

We select two training tasks that require fundamentally different reasoning approaches yet share core reusable subtasks. 
RefCOCOg~\citep{yu2016modeling} requires models to decompose complex referring expressions and generate precise spatial masks through bounding box and point predictions.
This task encourages learning subtasks like object detection, attribute recognition, and spatial relationship reasoning.
PixMo-Point~\citep{deitke2025molmo} presents a dual challenge where models must both enumerate objects and predict their precise 2D coordinates for each instance.
We additionally require the model to output the exact target-object count, making the task depend on both localization and quantitative reasoning.
Together, these tasks require multiple shared subtasks to solve.
For each source task, we use 1,000 training samples so that all trainable methods are compared under the same controlled adaptation budget.

\subsubsection{Evaluation benchmarks}

We evaluate on target benchmarks that reuse subtasks from the source tasks but require different task formulations and answer formats: 
segmentation and counting are tested in both transfer directions, and we add held-out spatial VQA benchmarks that neither source task was trained on.

Segmentation tasks test fine-grained spatial reasoning and language understanding.
We evaluate on ReasonSeg~\citep{lai2024lisa}, which demands complex logical reasoning for mask generation.
This benchmark evaluates whether counting-trained models can transfer learned subtasks like object detection and attribute recognition to precise localization tasks.

Counting tasks assess quantitative reasoning and global scene understanding. 
CountBench~\citep{paiss2023teaching} measures basic counting. 
To probe compositional counting, we construct ReasonCount, a diagnostic benchmark built from PixMo-Point~\citep{deitke2025molmo} images to evaluate more complex subtask assembly.
ReasonCount contains 2000 questions, comprised of two challenging tasks of
(1) referring expression counting that integrates attribute recognition with spatial reasoning, 
and (2) multi-object arithmetic requiring object categorization and numerical computation.
We report exact-count accuracy, and the ReasonCount images are disjoint from the 1K PixMo-Point examples used for training.
Further construction details with human validation results are in the supplementary material.

To test whether learned subtask assembly extends beyond segmentation and counting, we additionally evaluate on spatial reasoning and visual search benchmarks.
Specifically, we employ EgoOrientBench~\citep{jung2025isright} for egocentric orientation understanding and V*Bench~\citep{wu2024v} for guided visual search in high-resolution images.
These benchmarks share the fundamental subtasks acquired during training but demand novel assembly patterns to test cross-task transfer.
We evaluate on 500 randomly sampled examples from EgoOrientBench's most challenging ``choose" task and the full V*Bench validation set.

This evaluation design tests our central hypothesis: a model trained to assemble typed subtasks should transfer better when target tasks require new compositions of reusable subtasks, rather than the source task answer format alone.

\subsubsection{Baselines}

We compare our method against the following baselines to assess the effectiveness of our learning approach.
Pre-trained VLM serves as our zero-shot baseline, representing the base model's inherent capabilities across multiple vision-language tasks without any task-specific fine-tuning.

SFT (supervised fine-tuning) is the standard approach, where models are trained to directly predict final answers without intermediate reasoning steps, serving as a conventional fine-tuning baseline.

VCoT (visual chain-of-thought with RL) provides the most direct comparison to our approach, 
as it uses the same GRPO training framework but with unstructured natural language reasoning instead of structured subtasks. 
Like TARS, VCoT (RL) generates reasoning within \texttt{<think>} tags before producing answers in \texttt{<answer>} tags, 
but its reward function consists only of format verification and final answer accuracy reward, lacking our subtask format reward component. 
{This baseline tests the benefit of learning typed subtask assemblies under the same GRPO framework.
Controlled analyses further examine the roles of the library and reward components.}

\subsubsection{Implementation details}

We use Qwen2.5-VL-3B~\citep{bai2025qwen2} and Qwen3-VL-4B~\citep{yang2025qwen3} as the base models, with a frozen SAM2-Large~\citep{ravi2025sam} as the segmentation mask decoder for segmentation tasks in all methods.
Training is performed with GRPO using a batch size of 16 and the number of samples $G = 8$ per input.
The learning rate is set to $10^{-6}$ with weight decay of 0.01.
We use $\alpha = 0.5$ for exploration bonus and $\beta = 0.9$ for the repetition penalty term.
More details of the training configuration and an ablation study of $\alpha$ and $\beta$ are provided in the supplementary material.

\subsection{Main Results}

\begin{table*}[t]
    \centering
    \caption{Source task and cross-task performance. Each panel fixes the source task used for training; columns are grouped into the source task, cross-task, and spatial VQA. Scores for trained models are means over three seeds, with standard deviations provided in the supplementary material. Small numbers indicate changes from the corresponding zero-shot backbone. Metrics are GIoU for ReasonSeg and accuracy otherwise. Best trained result per backbone is in \textbf{bold}.}
    \label{tab:cross_task_comprehensive}
    \renewcommand{\arraystretch}{1.1}
    \setlength{\tabcolsep}{14pt}
    \scalebox{0.8}{
    \begin{tabular}{lcccccc}
        \toprule
        \multicolumn{7}{l}{\textbf{(a) Trained on segmentation (RefCOCOg)}} \\
        \midrule
        \multirow{2}{*}{Model} & \multicolumn{2}{c}{Source task} & \multicolumn{2}{c}{Cross-task} & \multicolumn{2}{c}{Spatial VQA} \\
        \cmidrule(lr){2-3} \cmidrule(lr){4-5} \cmidrule(lr){6-7}
        & ReasonSeg-val & ReasonSeg-test & CountBench & ReasonCount & EgoOrientBench & V* \\
        \midrule
        Qwen2.5-VL-3B & 54.5 & 47.6 & 72.5 & 14.0 & 28.2 & 70.7 \\
        \quad + SFT & 53.8\,{\scriptsize\textcolor{red}{-0.7}} & 47.8\,{\scriptsize\textcolor{Green}{+0.2}} & 72.6\,{\scriptsize\textcolor{Green}{+0.1}} & 14.0\,{\scriptsize\textcolor{Green}{+0.0}} & 27.9\,{\scriptsize\textcolor{red}{-0.3}} & 70.9\,{\scriptsize\textcolor{Green}{+0.2}} \\
        \quad + VCoT (RL) & 56.3\,{\scriptsize\textcolor{Green}{+1.8}} & 55.5\,{\scriptsize\textcolor{Green}{+7.9}} & 67.5\,{\scriptsize\textcolor{red}{-5.0}} & 14.8\,{\scriptsize\textcolor{Green}{+0.8}} & \textbf{36.2}\,{\scriptsize\textcolor{Green}{+8.0}} & 70.0\,{\scriptsize\textcolor{red}{-0.7}} \\
        \rowcolor{Green!6}\quad + TARS (Ours) & \textbf{58.1}\,{\scriptsize\textcolor{Green}{+3.6}} & \textbf{55.9}\,{\scriptsize\textcolor{Green}{+8.3}} & \textbf{72.6}\,{\scriptsize\textcolor{Green}{+0.1}} & \textbf{14.9}\,{\scriptsize\textcolor{Green}{+0.9}} & 34.9\,{\scriptsize\textcolor{Green}{+6.7}} & \textbf{74.2}\,{\scriptsize\textcolor{Green}{+3.5}} \\
        \midrule
        Qwen3-VL-4B & 64.9 & 64.8 & 90.4 & 17.0 & 38.4 & 83.8 \\
        \quad + SFT & 66.6\,{\scriptsize\textcolor{Green}{+1.7}} & 64.5\,{\scriptsize\textcolor{red}{-0.3}} & 90.5\,{\scriptsize\textcolor{Green}{+0.1}} & 16.9\,{\scriptsize\textcolor{red}{-0.1}} & 38.2\,{\scriptsize\textcolor{red}{-0.2}} & 83.6\,{\scriptsize\textcolor{red}{-0.2}} \\
        \quad + VCoT (RL) & 63.9\,{\scriptsize\textcolor{red}{-1.0}} & 62.9\,{\scriptsize\textcolor{red}{-1.9}} & 84.2\,{\scriptsize\textcolor{red}{-6.2}} & 19.7\,{\scriptsize\textcolor{Green}{+2.7}} & \textbf{51.1}\,{\scriptsize\textcolor{Green}{+12.7}} & 84.1\,{\scriptsize\textcolor{Green}{+0.3}} \\
        \rowcolor{Green!6}\quad + TARS (Ours) & \textbf{68.7}\,{\scriptsize\textcolor{Green}{+3.8}} & \textbf{66.0}\,{\scriptsize\textcolor{Green}{+1.2}} & \textbf{93.5}\,{\scriptsize\textcolor{Green}{+3.1}} & \textbf{23.6}\,{\scriptsize\textcolor{Green}{+6.6}} & 46.9\,{\scriptsize\textcolor{Green}{+8.5}} & \textbf{84.6}\,{\scriptsize\textcolor{Green}{+0.8}} \\
        \midrule\midrule
        \multicolumn{7}{@{}l}{\textbf{(b) Trained on counting (PixMo-Point)}} \\
        \midrule
        \multirow{2}{*}{Model} & \multicolumn{2}{c}{Source task} & \multicolumn{2}{c}{Cross-task} & \multicolumn{2}{c}{Spatial VQA} \\
        \cmidrule(lr){2-3} \cmidrule(lr){4-5} \cmidrule(lr){6-7}
        & CountBench & ReasonCount & ReasonSeg-val & ReasonSeg-test & EgoOrientBench & V* \\
        \midrule
        Qwen2.5-VL-3B & 72.5 & 14.0 & 54.5 & 47.6 & 28.2 & 70.7 \\
        \quad + SFT & 72.5\,{\scriptsize\textcolor{Green}{+0.0}} & 14.1\,{\scriptsize\textcolor{Green}{+0.1}} & 54.4\,{\scriptsize\textcolor{red}{-0.1}} & 47.6\,{\scriptsize\textcolor{Green}{+0.0}} & 27.8\,{\scriptsize\textcolor{red}{-0.4}} & 72.3\,{\scriptsize\textcolor{Green}{+1.6}} \\
        \quad + VCoT (RL) & 76.5\,{\scriptsize\textcolor{Green}{+4.0}} & 18.0\,{\scriptsize\textcolor{Green}{+4.0}} & 37.7\,{\scriptsize\textcolor{red}{-16.8}} & 35.8\,{\scriptsize\textcolor{red}{-11.8}} & 35.5\,{\scriptsize\textcolor{Green}{+7.3}} & 71.0\,{\scriptsize\textcolor{Green}{+0.3}} \\
        \rowcolor{Green!6}\quad + TARS (Ours) & \textbf{76.6}\,{\scriptsize\textcolor{Green}{+4.1}} & \textbf{20.1}\,{\scriptsize\textcolor{Green}{+6.1}} & \textbf{57.7}\,{\scriptsize\textcolor{Green}{+3.2}} & \textbf{54.8}\,{\scriptsize\textcolor{Green}{+7.2}} & \textbf{35.7}\,{\scriptsize\textcolor{Green}{+7.5}} & \textbf{73.5}\,{\scriptsize\textcolor{Green}{+2.8}} \\
        \midrule
        Qwen3-VL-4B & 90.4 & 17.0 & 64.9 & 64.8 & 38.4 & 83.8 \\
        \quad + SFT & 89.8\,{\scriptsize\textcolor{red}{-0.6}} & 17.0\,{\scriptsize\textcolor{Green}{+0.0}} & 63.6\,{\scriptsize\textcolor{red}{-1.3}} & 63.3\,{\scriptsize\textcolor{red}{-1.5}} & 38.1\,{\scriptsize\textcolor{red}{-0.3}} & 84.5\,{\scriptsize\textcolor{Green}{+0.7}} \\
        \quad + VCoT (RL) & 88.5\,{\scriptsize\textcolor{red}{-1.9}} & 24.6\,{\scriptsize\textcolor{Green}{+7.6}} & 67.2\,{\scriptsize\textcolor{Green}{+2.3}} & 65.3\,{\scriptsize\textcolor{Green}{+0.5}} & 52.1\,{\scriptsize\textcolor{Green}{+13.7}} & 83.6\,{\scriptsize\textcolor{red}{-0.2}} \\
        \rowcolor{Green!6}\quad + TARS (Ours) & \textbf{94.4}\,{\scriptsize\textcolor{Green}{+4.0}} & \textbf{29.2}\,{\scriptsize\textcolor{Green}{+12.2}} & \textbf{67.8}\,{\scriptsize\textcolor{Green}{+2.9}} & \textbf{68.4}\,{\scriptsize\textcolor{Green}{+3.6}} & \textbf{52.1}\,{\scriptsize\textcolor{Green}{+13.7}} & \textbf{84.8}\,{\scriptsize\textcolor{Green}{+1.0}} \\
        \bottomrule
    \end{tabular}
    }
\end{table*}
\begin{table}[!htbp]
    \centering
    \caption{Controlled mechanism comparisons on RefCOCOg 1K training and ReasonSeg/CountBench evaluation. Reward columns indicate whether RL optimizes subtask-format or final-answer feedback. All RL rows additionally use the reasoning format reward, and the Sub./Ans. columns toggle only the subtask format and answer accuracy reward terms; H is the full TARS objective.}
    \label{tab:mechanism_controls}
    \label{tab:assembly_controls}
    \renewcommand{\arraystretch}{1.1}
    \setlength{\tabcolsep}{7pt}
    \scalebox{0.8}{
    \begin{tabular}{c|c|c|cc|ccc}
            \toprule
            \multirow{2}{*}{ID} & \multirow{2}{*}{\shortstack{Subtask\\Library}} & \multirow{2}{*}{Train} &
            \multicolumn{2}{c|}{Reward} &
            \multicolumn{2}{c}{ReasonSeg} & \multirow{2}{*}{CountBench} \\
            \cmidrule(lr){4-5} \cmidrule(lr){6-7}
            & & & Sub. & Ans. & Val & Test & \\
            \midrule
            A & -- & none & -- & -- & 54.5 & 47.6 & 72.5 \\
            B & \checkmark & none & -- & -- & 21.1 & 16.4 & 19.1 \\
            \midrule
            C & -- & SFT & -- & -- & 55.3 & 47.9 & 72.3 \\
            D & \checkmark & SFT & -- & -- & 40.6 & 42.0 & 59.9 \\
            \midrule
            E & -- & RL & -- & \checkmark & 58.6 & 57.3 & 67.8 \\
            F & \checkmark & RL & \checkmark & -- & 45.3 & 44.1 & 51.9 \\
            G & \checkmark & RL & -- & \checkmark & \textbf{59.4} & \textbf{57.9} & 61.5 \\
            \midrule
            \rowcolor{Green!6}
            H & \checkmark & RL & \checkmark & \checkmark & \textbf{59.4} & 57.1 & \textbf{73.3} \\
            \bottomrule
    \end{tabular}
    }
\end{table}
Table~\ref{tab:cross_task_comprehensive} shows that typed subtask assembly consistently improves source-to-target transfer without sacrificing performance on the source task type.
SFT shows limited improvement in either source or target task types, 
while VCoT (RL) can improve the trained task yet yields inconsistent gains on target tasks: trained on counting, it drops ReasonSeg by 16.8/11.8 GIoU on Qwen2.5-VL-3B,
and trained on segmentation, it loses 5.0 and 6.2 points on CountBench with the two backbones.
On Qwen3-VL-4B, it even falls below the zero-shot model on its own segmentation source task.
In contrast, TARS improves every cross-task metric over the zero-shot backbone and outperforms VCoT (RL) in both transfer directions on both backbones, while achieving the best score on all source task benchmarks.

On the held-out spatial VQA benchmarks, which neither source task covers, TARS improves over the zero-shot backbone on both EgoOrientBench and V* across the two training tasks and base VLMs, achieving the best V* accuracy in every setting, whereas the other two baselines earn no improvements.
This suggests that the learned subtask assembly is not merely a task-specific answer pattern, but can be reused when target tasks require different compositions of subtasks.
Taken together, these findings indicate that TARS reduces source task-specific over-optimization by learning typed subtask assemblies that can be reused across target tasks.

\subsection{Controlled Analyses of Subtask Assembly}

{We investigate how learning to assemble subtasks contributes to the transfer gains in Table~\ref{tab:cross_task_comprehensive}.
We first examine the roles of the typed library and reward design, 
then analyze how the learned policy adapts its subtask use to target tasks and whether its intermediate steps are semantically meaningful.
The following analyses use the best-seed Qwen2.5-VL-3B checkpoints.}

\paragraph{Composite rewards are key to compositional transfer.}
Table~\ref{tab:mechanism_controls} isolates the contribution of each design choice, categorized by the usage of the typed subtask library, the training paradigm (none, SFT, or RL), and the optimized reward signals. 
Rows A--B serve as non-training controls: A represents the zero-shot base model, while B augments it with a few-shot typed-decomposition prompt. 
Rows C--D represent SFT baselines: C is trained solely on final answers, whereas D is trained to mimic structured reasoning traces from an external teacher (GPT-4o), utilizing the typed library without RL. 
Rows E--H constitute the RL-based controls: E represents free-form VCoT (RL) without the typed library; F and G retain the library but optimize only the format or final-answer signal, respectively; and H represents the full TARS objective, which combines both signals multiplicatively.
Details for each configuration are provided in the supplementary material.

Among these configurations, RL methods with final-answer feedback improve source task segmentation performance. 
However, only H (TARS) successfully maintains performance on counting tasks (CountBench: 73.3, compared to 61.5 for answer-only G and 67.8 for free-form E). 
Notably, the typed library without RL (B) or via SFT (D) underperforms the base model on the cross-task metric, and optimizing either reward component in isolation (F, G) fails to enable transfer. 
This demonstrates that performance gains arise not from the library or formatting signal independently, but from the synergistic coupling of subtask-format feedback with final-answer accuracy, preventing the policy from over-fitting to source task answers.
Additional counting-trained control results, which show similar tendencies, are in the supplementary material.
\begin{table}[ht]
    \centering
    \caption{Reward component ablation. Models are trained on RefCOCOg and evaluated on ReasonSeg.}
    \label{tab:reward_ablation}
    \renewcommand{\arraystretch}{1.1}
    \setlength{\tabcolsep}{12pt}
    \scalebox{0.8}{
        \begin{tabular}{cc|cc}
            \toprule
            \multicolumn{2}{c|}{Reward Components} & \multicolumn{2}{c}{ReasonSeg} \\
            \cmidrule(lr){1-2} \cmidrule(lr){3-4}
            Exploration Bonus & Repetition Penalty & val & test \\
            \midrule
            -- & -- & 47.9 & 44.5 \\
            \checkmark & -- & 58.2 & 54.0 \\
            \checkmark & \checkmark & \textbf{59.4} & \textbf{57.1} \\
            \bottomrule
        \end{tabular}
    }
\end{table}

\vspace{-2mm}
\paragraph{Reward components shape reasoning chains.}
Table~\ref{tab:reward_ablation} analyzes the impact of the two shaping terms within $r_{\text{subtask}}$ using the RefCOCOg training set. 
We observe that removing the exploration bonus reduces the model's incentive to utilize a diverse subtask set, subsequently degrading zero-shot transfer performance on ReasonSeg. 
Furthermore, the inclusion of a repetition penalty yields additional performance gains, confirming that our full reward formulation does not simply enforce syntactic correctness but effectively regularizes the structure of the generated reasoning chains.
\begin{figure}[t]
    \centering
    \begin{subfigure}{\linewidth}
        \centering
        \includegraphics[width=\linewidth]{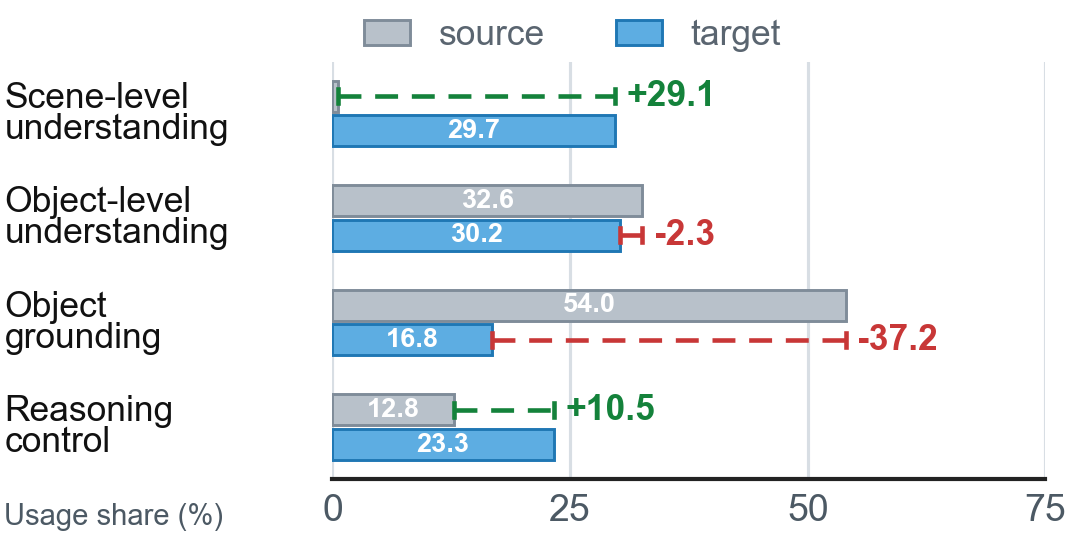}
        \caption{Segmentation $\rightarrow$ Counting.}
    \end{subfigure}
    \vspace{-0.6em}
    \begin{subfigure}{\linewidth}
        \centering
        \includegraphics[width=\linewidth]{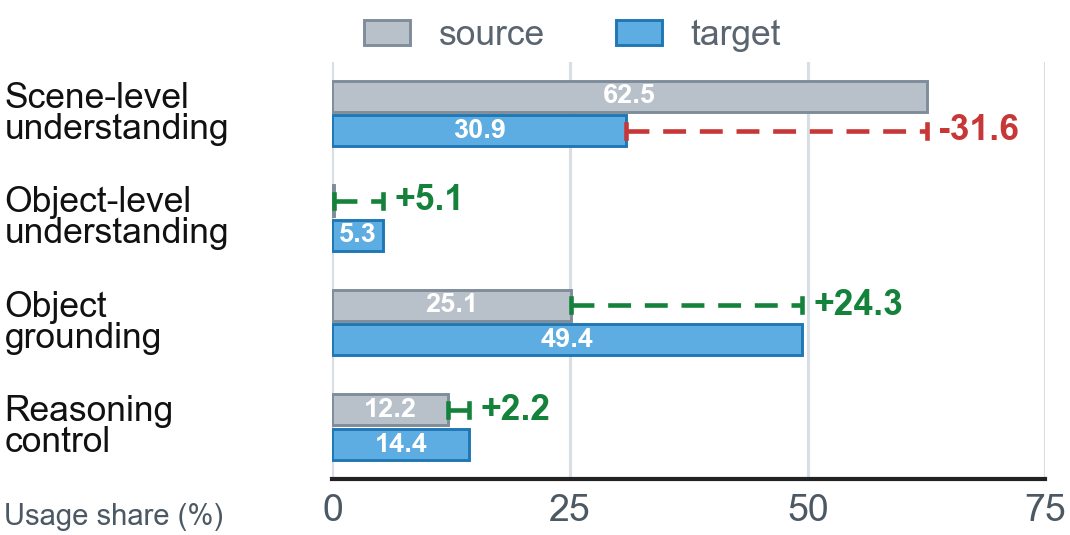}
        \caption{Counting $\rightarrow$ Segmentation.}
    \end{subfigure}
    \caption{Subtask-group usage before and after transfer. Bars represent absolute usage shares for source and target tasks, while bracket markers indicate the net change (in percentage points) from source to target task.}
    \label{fig:grouped_subtask_usage}
\end{figure}
\begin{figure*}[!ht]
    \centering
    \includegraphics[width=\textwidth]{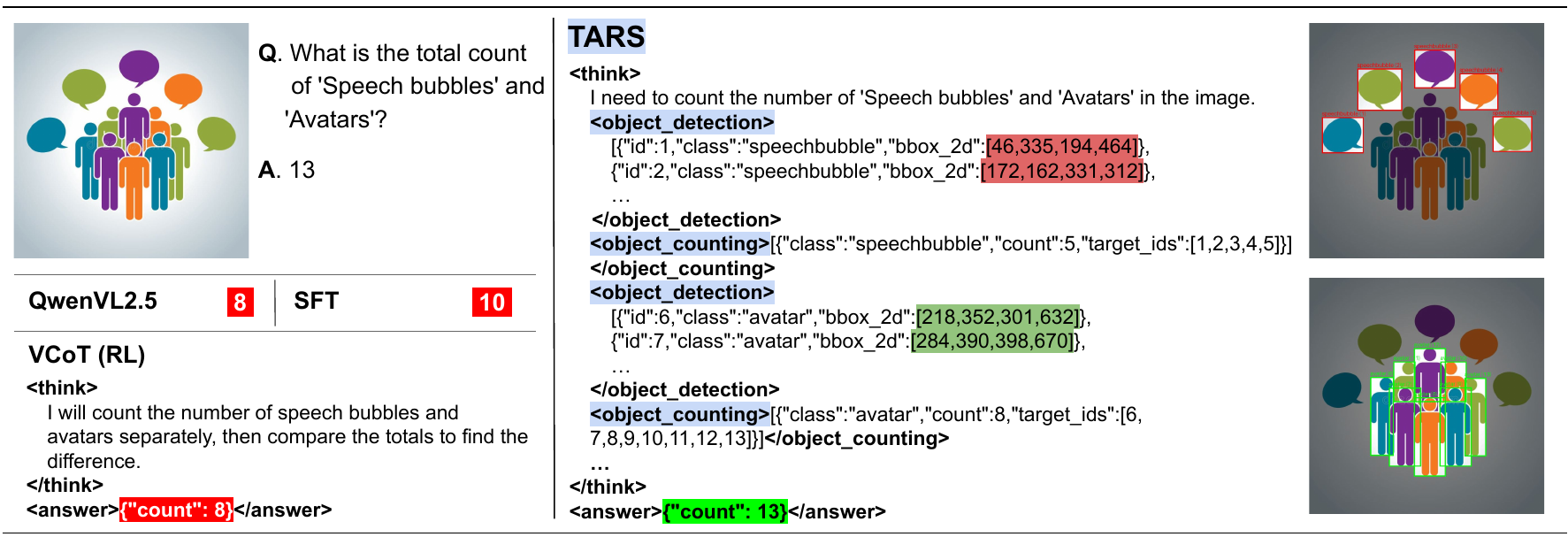}
    \caption{ReasonCount execution example. TARS solves the arithmetic counting query by decomposing the scene into explicit detection and counting subtasks, while SFT and VCoT (RL) produce incorrect counts.}
    \label{fig:qualitative_counting_main}
    \label{fig:qualitative_counting}
\end{figure*}

\paragraph{TARS learns adaptive subtask assembly.}
A truly transferable assembly policy should dynamically adapt its subtask selection to the requirements of the target task, rather than replaying a rigid, source-specific sequence. 
To verify this, we track how TARS distributes its generated subtasks across the four categories defined in Table~\ref{tab:subtask_library}, comparing usage patterns between the source and target tasks in Figure~\ref{fig:grouped_subtask_usage}. 
We observe adaptive shifts aligned with target task demands: for instance, when a model trained for segmentation is evaluated on counting, it reduces its reliance on object grounding in favor of scene-level understanding. Conversely, a model for counting shifts toward object grounding when faced with segmentation tasks. 
This shows that TARS recomposes subtasks in response to the target task's needs, rather than merely repeating a memorized reasoning chain.
Removing any subtask group from the inference library of a fixed checkpoint reduces transfer performance, supporting the library's functional role, as described in the group-wise knockout results in the supplementary material.
\begin{figure}[!htbp]
    \centering
    \includegraphics[width=\linewidth]{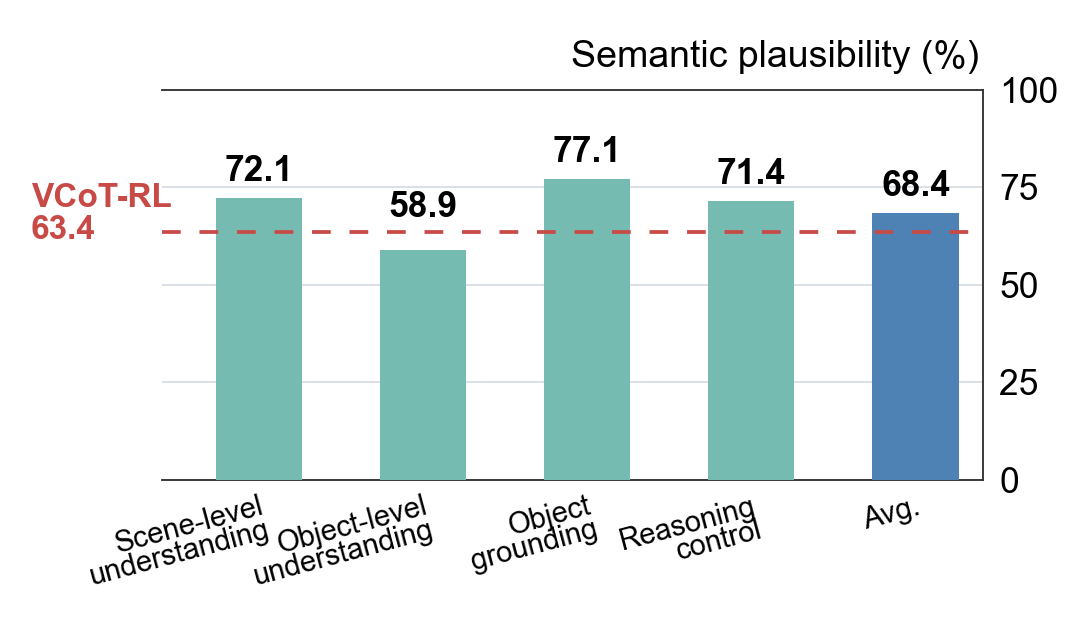}
    \caption{GPT-4o-based semantic plausibility diagnostic for RefCOCOg-trained models evaluated on CountBench. Bars represent the group-wise fraction of subtask steps judged semantically plausible; the dotted line indicates the baseline performance of free-form VCoT (RL).}
    \label{fig:subtask_semantic_plausibility}
\end{figure}
\vspace{-2mm}

\paragraph{Typed subtasks yield meaningful semantic grounding.}
Our reward couples subtask-format feedback with final-answer accuracy, allowing the model to learn subtask assembly without direct supervision of intermediate reasoning.
To examine the plausibility of this subtask semantics,
we use GPT-4o as a semantic judge to evaluate each step, reporting the results in Figure~\ref{fig:subtask_semantic_plausibility}.
TARS achieves an average plausibility of 68.4\%, outperforming the 63.4\% observed in free-form VCoT (RL). 
Furthermore, a human audit reveals an 84.0\% agreement rate with judge evaluations ($\kappa=0.59$), validating this metric as a calibrated diagnostic rather than a primary performance indicator. 
{Additionally, the judge finds 88.7\% of correct-answer trajectories plausible while finding only 17.9\% for incorrect traces,
indicating that final-answer accuracy is correlated with the semantic content of traces, not just the schema.}
The detailed setup is provided in the supplementary material.
These findings suggest that although TARS does not receive explicit rewards for semantic accuracy, its typed subtasks are more semantically grounded than free-form reasoning, even without direct supervision.
{Together with the subtask knockout analysis, the results demonstrate that the learned structure serves a functional role rather than being merely decorative.}

\subsection{Qualitative Results}

Figure~\ref{fig:qualitative_counting_main} shows that TARS makes the counting procedure explicit---detecting each object type, counting instances, then composing the totals---therefore its intermediate steps are traceable at the subtask level.
SFT and VCoT (RL) instead produce incorrect counts, without exposing the same identifiable step-level evidence.
This example illustrates how typed detection and counting outputs support the assembly of a correct solution.
More qualitative examples are provided in the supplementary material.

%% file: sec/5_conclusion.tex
\section{Conclusion}
\label{sec:conclusion} 

We presented TARS, a structured RL framework that trains VLMs to assemble typed subtasks for cross-task transfer.
By making intermediate reasoning parseable and automatically rewardable, TARS provides supervision beyond final-answer correctness without requiring human-written traces or external semantic verifiers.
Across segmentation, counting, and spatial VQA transfer settings, learning an assembly policy over reusable visual operations transfers more stably than the same-backbone SFT or VCoT (RL).
{Compared with free-form reasoning RL, TARS outperforms it in both source and cross-task benchmarks, and extends these gains to spatial VQA tasks.}
These findings support subtask assembly as a practical mechanism for moving VLM adaptation beyond task-specific answer fitting.
TARS currently uses a predefined subtask library, which keeps the intermediate subtasks controllable and format-verifiable.
We plan to extend this framework so that the subtask library can be discovered, merged, or adapted automatically while preserving the same format-verifiable training interface.

%% file: sec/X_suppl.tex
\appendix

\renewcommand{\thetable}{\thesection\arabic{table}}
\renewcommand{\thefigure}{\thesection\arabic{figure}}

\section{Implementation and Dataset Details}

\subsection{Training Configuration Details}
\label{sec:training_details}

\paragraph{Training settings.}
Table~\ref{tab:hyperparameters} provides default hyperparameter configurations used in our experiments.
We use VeRL~\citep{sheng2025hybridflow} as the base codebase for implementing GRPO training.
The RL training is conducted on 8 NVIDIA A6000 48GB GPUs, 
with a batch size of 16 and a GRPO group size of 8.
The maximum generation length is set to 2000 tokens.
We employ a constant learning rate of 1e-6 with an AdamW optimizer, and train for 250 steps. 
We apply the KL divergence term with a coefficient of 1e-2 to stabilize training.
\begin{table}[h]
    \centering
    \setlength{\aboverulesep}{0pt}
    \setlength{\belowrulesep}{0pt}
    \caption{Default training hyperparameter settings.}
    \label{tab:hyperparameters}
    \renewcommand{\arraystretch}{1.1}
    \setlength{\tabcolsep}{6.5mm}
    \scalebox{0.8}{
        \begin{tabular}{p{0.58\columnwidth}|>{\centering\arraybackslash}p{0.3\columnwidth}}
            \toprule
            Hyperparameter & Value \\
            \midrule
            Base Model & Qwen2.5-VL-3B \\
            Optimizer & AdamW \\
            Learning Rate & $10^{-6}$ \\
            Weight Decay & 0.01 \\
            KL Coefficient & 0.01 \\
            Batch Size & 16 \\
            GRPO Samples per Input & 8 \\
            Maximum generation Length & 2000 \\
            Total Training Steps & 250 \\
            \midrule
            \multicolumn{2}{l}{\textit{Reward Function Hyperparameters}} \\
            $\alpha$ (exponential bonus) & 0.5 \\
            $\beta$ (repetition penalty) & 0.9 \\
            \bottomrule
        \end{tabular}
    }
\end{table}

\subsection{Reward Calculation Details}
\label{sec:reward_details}

\paragraph{Reasoning format reward calculation.}
The reasoning format reward $r_{\text{reasoning}}$ ensures proper output structure through binary verification of two components.
First, we check whether the reasoning process is properly enclosed within \verb|<think>|...\verb|</think>| tags. 
Second, we verify that the final answer is enclosed within \verb|<answer>|...\verb|</answer>| tags and contains a valid JSON format with required fields 
(``bbox\_2d" and ``point\_2d" for segmentation tasks, ``count" and ``points" for counting tasks).

The reasoning format reward is defined as 
\begin{equation}
    r_{\text{reasoning}} = 0.2 \cdot \mathds{1}[\text{valid\_think}] + 0.8 \cdot \mathds{1}[\text{valid\_answer}],
\end{equation}
where $\mathds{1}[\cdot]$ returns 1 if the format is valid and 0 otherwise. 
We assign higher weight to the answer format to emphasize producing correctly structured final outputs.

\paragraph{Segmentation task accuracy reward calculation.}
For referring segmentation tasks, we follow the practice of Seg-Zero~\citep{liu2025seg},
including the threshold values in each reward component.
The answer accuracy reward $r_{\text{answer}}^{\text{seg}}$ evaluates three components of the predicted output:
\begin{equation}
    r_{\text{answer}}^{\text{seg}} = \frac{1}{3}(r_{\text{bbox}} + r_{\text{corner}} + r_{\text{point}}),
\end{equation}
where each component is defined as
\begin{align}
    r_{\text{bbox}} &= \mathds{1} [\text{IoU}(\text{bbox}_{\text{pred}}, \text{bbox}_{\text{gt}}) > 0.5], \\
    r_{\text{corner}} &= \mathds{1} [\frac{1}{4} \sum_{i=1}^4 d(\text{corner}_i^{\text{pred}}, \text{corner}_i^{\text{gt}}) < 10], \\
    r_{\text{point}} &= \mathds{1}[d(\text{point}_{\text{pred}}, \text{point}_{\text{gt}}) < 30].
\end{align}
Here, $d(\cdot, \cdot)$ denotes Euclidean distance in pixels, and $\mathds{1}[\cdot]$ is the indicator function.

\paragraph{Counting task accuracy reward calculation.}
For counting tasks, the answer accuracy reward $r_{\text{answer}}^{\text{count}}$ combines count accuracy with a localization score:
\begin{equation}
    r_{\text{answer}}^{\text{count}} = \frac{1}{2} (r_{\text{count}} + r_{\text{localization}}),
\end{equation}
where:
\begin{align}
    r_{\text{count}} &= \mathds{1}[\text{count}_{\text{pred}} = \text{count}_{\text{gt}}], \\
    \pi^* &= \operatorname*{argmin}_{\pi \in \Pi_{|\mathcal{P}|,|\mathcal{G}|}} \sum_{(i,j)\in\pi} d(p_i, g_j), \\
    r_{\text{localization}} &= \frac{|\{(i,j)\in\pi^* : d(p_i, g_j) < 50\}|}{\max(|\mathcal{P}|, |\mathcal{G}|)}.
\end{align}
Here, $\mathcal{P} = \{p_1, \ldots, p_{|\mathcal{P}|}\}$ represents the predicted 2D points, 
$\mathcal{G} = \{g_1, \ldots, g_{|\mathcal{G}|}\}$ represents the ground truth 2D points, 
$\Pi_{|\mathcal{P}|,|\mathcal{G}|}$ is the set of one-to-one matchings between the predicted and ground-truth points, 
and $\pi^*$ is the minimum-distance assignment obtained by Hungarian matching. 
The localization reward is the number of matched pairs within a 50-pixel threshold, normalized by the larger of the predicted and ground-truth counts.
We set this tolerance based on preliminary pilot runs, where this value provided a stable localization reward signal during early training.

\subsection{Full Subtask Output Schemas}
\label{sec:full_subtask_schemas} 

Table~\ref{tab:full_subtask_schema} provides the complete schema version of the compact main-paper subtask table. 
These subtasks are grouped into four functional levels:
scene-level understanding, object-level understanding, object grounding, and reasoning control.
Here we list its role and the exact typed JSON output it must emit for each subtask. 
These schemas define what the reasoning-format and subtask-format rewards parse during training: 
a subtask is counted as valid only when its output matches the schema.
\begin{table*}[t]
    \centering
    \setlength{\aboverulesep}{0pt}
    \setlength{\belowrulesep}{0pt}
    \caption{Full predefined subtasks and output formats used by TARS.}
    \label{tab:full_subtask_schema}
    \renewcommand{\arraystretch}{1.0}
    \setlength{\tabcolsep}{4pt}
    \scalebox{0.76}{
        \begin{tabular}{l|p{7cm}|p{11.2cm}}
            \toprule
            Subtask & Description & Output Format \\
            \midrule
            Query Decomposition & Decomposes the main query into smaller, manageable sub-queries. & \{\texttt{"main\_query": str, "sub\_queries":[str, ...]}\} \\
            \midrule
            Object Detection & Detects all significant objects in the image and assigns them a unique ID. & [\{\texttt{"id": int, "class": str, "bbox\_2d":[x1,y1,x2,y2]}\}] \\
            \midrule
            Pixel Segmentation & Segments objects and their precise segmentation points. & [\{\texttt{"id": int, "bbox\_2d": [x1,y1,x2,y2], "point\_2d":[x,y]}\}] \\
            \midrule
            Attribute Recognition & Identifies specific attributes like color, state, or material for a detected object. & [\{\texttt{"id": int, "attributes":[str,...]}\}] \\
            \midrule
            Captioning & Makes a caption for the image based on the detected objects. & [\{\texttt{"caption": str, "target\_ids": [int,...]}\}] \\
            \midrule
            Relation Reasoning & Finds spatial or semantic relationships between two objects, e.g., ``object\_1 is on top of object\_2''. & [\{\texttt{"object\_1":int, "relation":str, "object\_2":int}\}] \\
            \midrule
            Object Counting & Counts the number of objects of a specific class. & [\{\texttt{"class": str, "count": int, "target\_ids": [int,...]}\}] \\
            \midrule
            Verification & Verifies a previous step's result and determines its validity. & \{\texttt{"claim": str, "verification": str, "status":"VALID|FAIL"}\} \\
            \midrule
            Summary & Summarizes the reasoning process. & \{\texttt{"summary": str}\} \\
            \bottomrule
        \end{tabular}
    }
\end{table*}

\subsection{Prompt Templates}

Our prompt is designed to guide the model to initiate generating structured reasoning chains using predefined subtasks.
We define a system instruction that outlines the task, available subtasks, and specific rules and an example for formatting the output.
To illustrate the expected behavior, we include a detailed example demonstrating the use of subtasks within the reasoning process.
\begin{promptbox}[title=System Instruction]
    You are a helpful assistant. Your task is to accurately find objects or answer questions based on the user's query. \\
    To do this, you must reason step-by-step within \verb|<think>|\verb|</think>| tags. During your reasoning, you will use structured subtask tags to organize your visual analysis and reasoning process. Follow a logical workflow: first understand the query and the scene, then analyze the visual details, reason about the findings, and finally synthesize your answer. \\

    **AVAILABLE SUBTASK TAGS** (Use these tools inside your \verb|<think>| block whenever you need to perform a specific task): \\

    \{Subtasks\}\\

    \{Rules\}\\

    \{Example\}
\end{promptbox}
\begin{promptbox}[title=User Prompt]
    \verb|<image>|\\
    Question: ``Please find ``\{Question\}" with bboxs and points."
\end{promptbox}
\begin{promptbox}[title=Task-specific Rules]
    **IMPORTANT RULES**:\\
    - Your entire reasoning process MUST be enclosed in one \verb|<think>|...\verb|</think>| block.\\
    - You MUST include explanatory text AND subtask tags within the \verb|<think>| block.\\
    - Each subtask tag's content MUST be a valid JSON object or array as specified, with NO extra text.\\
    - Your final output, outside the \verb|<think>| block, MUST be in an \verb|<answer>|...\verb|</answer>| tag and contain ONLY the JSON array of the final objects, formatted as [\{``bbox\_2d": [x1,y1,x2,y2], ``point\_2d": [x,y]\}].
\end{promptbox}
\begin{promptbox}[title=Task-specific Example]
    **EXAMPLE**:\\
    Question: ``Please find ```the yellow taxi'" with bbox and points."\\
    \verb|<think>|\\
    Straightforward object detection task. Scanning for vehicles. \\
    \verb|<object_detection>| [\{ ``id": 1, ``class": ``taxi", ``bbox\_2d": [150, 280, 450, 420] \}, \{``id": 2, ``class": ``car", ``bbox\_2d": [500, 300, 700, 440] \}] \verb|</object_detection>|\\
    Checking color attributes to confirm it's yellow. \\
    \verb|<attribute_recognition>|\\{}
    [\{ ``id": 1, ``attributes": [ ``color: yellow", ``taxi\_sign", ``license\_plate" ] \}]  \\
    \verb|</attribute_recognition>|\\
    Found it! Getting the center point.\\
    \verb|<pixel_segmentation>| [\{ ``id": 1, ``bbox\_2d": [150, 280, 450, 420], ``point\_2d": [300, 350] \}] \verb|</pixel_segmentation>|\\
    \verb|</think>|\\
    \verb|<answer>| [\{ ``bbox\_2d": [150, 280, 450, 420], ``point\_2d": [300, 350] \}] \verb|</answer>|
\end{promptbox}

\subsection{Details on ReasonCount Benchmark}

We introduce ReasonCount, 
a benchmark that complements existing simple counting benchmarks like CountBench with more complex multi-step reasoning and visual understanding. 
While CountBench simply focuses on basic object counting, ReasonCount tests whether models can handle complex referring expression understanding and arithmetic reasoning across counts of different objects.

\paragraph{Dataset construction.}
\begin{figure}[htbp]
    \centering
    \includegraphics[width=0.95\columnwidth]{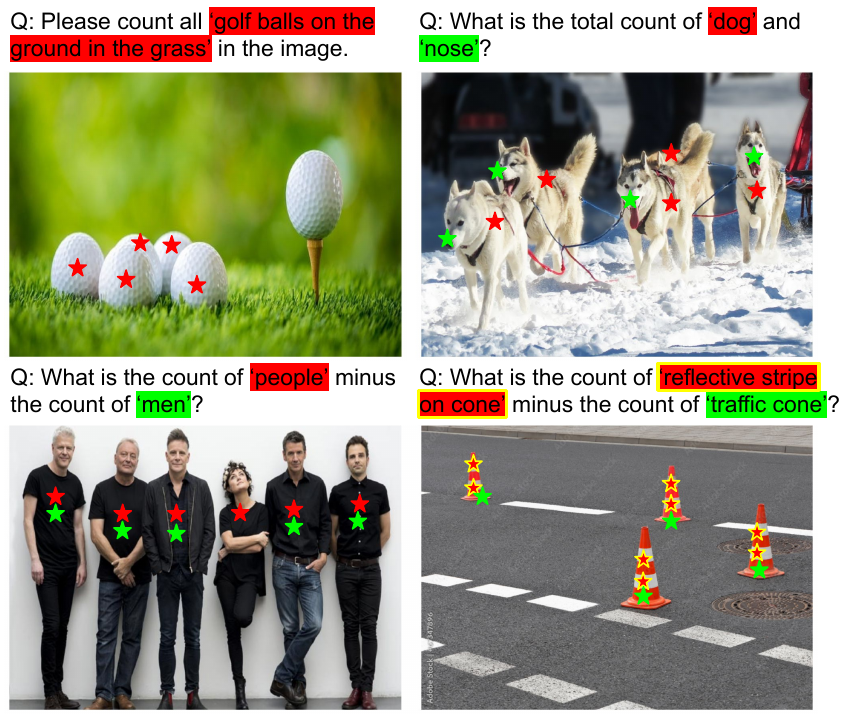}
    \caption{ReasonCount samples. This benchmark includes both arithmetic and referring counting tasks.}
    \label{fig:reasoncount_samples}
\end{figure}
ReasonCount is constructed by filtering and processing data from the PixMo-Point dataset~\citep{deitke2025molmo}, 
which contains diverse real-world scenes with annotated objects.
We use ReasonCount as a test-only diagnostic benchmark.
It includes arithmetic counting and referring expression counting questions, all built from PixMo-Point images.
To prevent evaluation leakage, all images used in ReasonCount are excluded from the PixMo-Point source-task training subsets used for TARS and all baselines.  

For \textbf{complex attribute counting}, we select samples with long, complex referring expressions from the original dataset, 
ensuring questions require deeper reasoning about object attributes and relationships:\begin{itemize}
    \item Please count all `dogs that are standing' in the image.
    \item Please count all `photographs in nature' in the image.\end{itemize}

For \textbf{arithmetic counting}, we create new questions that require adding or subtracting counts of different object categories, 
testing multi-step numerical reasoning:\begin{itemize}
    \item What is the total count of `odd-numbered cards' and `face cards'?
    \item What is the count of `silverware' minus the count of `knife'?\end{itemize}

By utilizing this benchmark, we analyze whether segmentation-trained models can reuse grounding, attribute, and counting operations under a different answer format.
Examples are provided in Figure~\ref{fig:reasoncount_samples}.

\paragraph{Human validation.}
\vspace{-3mm}
\begin{table}[!htbp]
    \centering
    \setlength{\aboverulesep}{0pt}
    \setlength{\belowrulesep}{0pt}
    \caption{ReasonCount human and GPT validation.}
    \vspace{-3mm}
    \label{tab:reasoncount_human}
    \renewcommand{\arraystretch}{1.1}
    \setlength{\tabcolsep}{10pt}
    \scalebox{0.8}{
    \begin{tabular}{l|cc|cc|cc}
            \toprule
            \multirow{2}{*}{Validator} & \multicolumn{2}{c|}{Arithmetic} & \multicolumn{2}{c|}{Referring} & \multicolumn{2}{c}{Combined} \\
            \cmidrule(lr){2-3} \cmidrule(lr){4-5} \cmidrule(lr){6-7}
            & Acc & MAE & Acc & MAE & Acc & MAE \\
            \midrule
            GPT-4o & 20.0 & 2.64 & 22.0 & 2.28 & 21.0 & 2.46 \\
            Human & 62.0 & 0.68 & 78.0 & 0.56 & {70.0} & {0.62} \\
            \bottomrule
    \end{tabular}
    }
\end{table}
We human-validated 100 randomly sampled ReasonCount items, and evaluated GPT-4o on the same subset.
Table~\ref{tab:reasoncount_human} shows that humans reach 70.0\% exact match, far above GPT-4o.
This large gap shows the labels are attainable, showing that ReasonCount is difficult rather than ill-posed.
The low human MAE further suggests that remaining errors are mostly minor counting slips rather than ambiguity.
Moreover, the small margins on this benchmark reflect its difficulty at the 3B scale rather than a limit of the method, as TARS achieves larger ReasonCount gains with Qwen3-VL-4B.

\section{Additional Performance Evaluations}
\begin{table*}[t]
    \centering
    \caption{Results from Table~2 with mean\,$\pm$\,standard deviation over three seeds on source-task and cross-task performance for both backbones. 
    Metrics are GIoU for ReasonSeg, choice accuracy for EgoOrientBench, and accuracy otherwise. 
    Best trained result per backbone is in \textbf{bold}.}
    \label{tab:multiseed}
    \newcommand{\sd}[1]{\,{\scriptsize$\pm$#1}}
    \renewcommand{\arraystretch}{1.1}
    \setlength{\tabcolsep}{14pt}
    \scalebox{0.8}{
    \begin{tabular}{lcccccc}
        \toprule
        \multicolumn{7}{l}{\textbf{(a) Trained on segmentation (RefCOCOg)}} \\
        \midrule
        \multirow{2}{*}{Model} & \multicolumn{2}{c}{Source task} & \multicolumn{2}{c}{Cross-task} & \multicolumn{2}{c}{Spatial VQA} \\
        \cmidrule(lr){2-3} \cmidrule(lr){4-5} \cmidrule(lr){6-7}
        & ReasonSeg-val & ReasonSeg-test & CountBench & ReasonCount & EgoOrientBench & V* \\
        \midrule
        Qwen2.5-VL-3B & 54.5 & 47.6 & 72.5 & 14.0 & 28.2 & 70.7 \\
        \quad + SFT & 53.8\sd{1.5} & 47.8\sd{0.1} & 72.6\sd{0.4} & 14.0\sd{0.1} & 27.9\sd{0.1} & 70.9\sd{1.7} \\
        \quad + VCoT (RL) & 56.3\sd{2.2} & 55.5\sd{2.1} & 67.5\sd{1.0} & 14.8\sd{0.3} & \textbf{36.2}\sd{1.7} & 70.0\sd{0.3} \\
        \rowcolor{Green!6}\quad + TARS (Ours) & \textbf{58.1}\sd{1.6} & \textbf{55.9}\sd{1.1} & \textbf{72.6}\sd{3.0} & \textbf{14.9}\sd{0.3} & 34.9\sd{1.7} & \textbf{74.2}\sd{1.2} \\
        \midrule
        Qwen3-VL-4B & 64.9 & 64.8 & 90.4 & 17.0 & 38.4 & 83.8 \\
        \quad + SFT & 66.6\sd{0.3} & 64.5\sd{0.3} & 90.5\sd{0.3} & 16.9\sd{0.0} & 38.2\sd{0.3} & 83.6\sd{0.6} \\
        \quad + VCoT (RL) & 63.9\sd{3.4} & 62.9\sd{4.7} & 84.2\sd{1.7} & 19.7\sd{1.0} & \textbf{51.1}\sd{1.7} & 84.1\sd{0.8} \\
        \rowcolor{Green!6}\quad + TARS (Ours) & \textbf{68.7}\sd{1.4} & \textbf{66.0}\sd{0.6} & \textbf{93.5}\sd{0.2} & \textbf{23.6}\sd{0.6} & 46.9\sd{1.0} & \textbf{84.6}\sd{2.5} \\
        \midrule\midrule
        \multicolumn{7}{l}{\textbf{(b) Trained on counting (PixMo-Point)}} \\
        \midrule
        \multirow{2}{*}{Model} & \multicolumn{2}{c}{Source task} & \multicolumn{2}{c}{Cross-task} & \multicolumn{2}{c}{Spatial VQA} \\
        \cmidrule(lr){2-3} \cmidrule(lr){4-5} \cmidrule(lr){6-7}
        & CountBench & ReasonCount & ReasonSeg-val & ReasonSeg-test & EgoOrientBench & V* \\
        \midrule
        Qwen2.5-VL-3B & 72.5 & 14.0 & 54.5 & 47.6 & 28.2 & 70.7 \\
        \quad + SFT & 72.5\sd{0.4} & 14.1\sd{0.1} & 54.4\sd{0.9} & 47.6\sd{0.3} & 27.8\sd{0.0} & 72.3\sd{0.5} \\
        \quad + VCoT (RL) & 76.5\sd{2.2} & 18.0\sd{2.7} & 37.7\sd{2.5} & 35.8\sd{1.9} & 35.5\sd{2.9} & 71.0\sd{1.1} \\
        \rowcolor{Green!6}\quad + TARS (Ours) & \textbf{76.6}\sd{1.5} & \textbf{20.1}\sd{1.2} & \textbf{57.7}\sd{2.7} & \textbf{54.8}\sd{2.3} & \textbf{35.7}\sd{3.7} & \textbf{73.5}\sd{1.3} \\
        \midrule
        Qwen3-VL-4B & 90.4 & 17.0 & 64.9 & 64.8 & 38.4 & 83.8 \\
        \quad + SFT & 89.8\sd{0.1} & 17.0\sd{0.1} & 63.6\sd{0.4} & 63.3\sd{0.5} & 38.1\sd{0.2} & 84.5\sd{0.3} \\
        \quad + VCoT (RL) & 88.5\sd{0.7} & 24.6\sd{1.5} & 67.2\sd{1.7} & 65.3\sd{3.8} & {52.1}\sd{1.7} & 83.6\sd{2.7} \\
        \rowcolor{Green!6}\quad + TARS (Ours) & \textbf{94.4}\sd{0.5} & \textbf{29.2}\sd{0.7} & \textbf{67.8}\sd{0.3} & \textbf{68.4}\sd{0.4} & \textbf{52.1}\sd{1.8} & \textbf{84.8}\sd{1.0} \\
        \bottomrule
    \end{tabular}
    }
\end{table*}

\subsection{Multi-Seed and Multi-Backbone Evaluation}

To assess the sensitivity of the transfer with TARS to the training seed or backbone,
we report means and standard deviations over three training seeds for both Qwen2.5-VL-3B and Qwen3-VL-4B.
All settings use the same 1K source-task budget, hyperparameters, and evaluation suite as the main experiments. 
Table~\ref{tab:multiseed} reports the means and standard deviations of the results from both backbones.

\paragraph{The transfer gains persist across training seeds.}
On both backbones, TARS achieves the highest mean score on every cross-task benchmark in both transfer directions, outperforming SFT and VCoT (RL).
VCoT (RL) explores free-form reasoning chains during source-task training, 
leaving open which parts of a learned chain will transfer to a new task.
TARS learns to compose typed subtasks that can be recombined on the target task, 
making transfer less dependent on discovering a reasoning chain that happens to generalize.

TARS's cross-task advantage persists across training seeds, and is especially clear after counting training on Qwen2.5-VL-3B,
where TARS leads VCoT (RL) by roughly 20 in GIoU on each ReasonSeg split, 
compared with standard deviations of only 2--3 across seeds for either method.
On spatial VQA, TARS consistently improves on the zero-shot backbone, with gains that generally exceed one standard deviation across seeds, whereas SFT yields negligible changes and VCoT (RL) improves EgoOrientBench but leaves V* essentially unchanged.

\paragraph{Transfer advantage is retained on the stronger backbone.}
A stronger pretrained backbone provides a better starting point for generalization and can therefore improve cross-task transfer.
TARS retains its advantage under these more favorable conditions, achieving the highest mean cross-task scores in both training directions.
Although VCoT (RL) also benefits from the stronger backbone, its gains over the zero-shot model vary across the cross-task and spatial VQA benchmarks. 
TARS, in comparison, improves on both spatial VQA benchmarks and achieves substantial cross-task gains.
These results show that the benefit of learning to assemble typed subtasks persists as the backbone becomes more capable.

\subsection{Specialist and generalist comparisons}

We compare TARS with specialist models and generalist VLMs.
We evaluate the single best checkpoint for each backbone and source-task combination,
and report the results in Tables~\ref{tab:specialist_comparison_segmentation}, \ref{tab:specialist_comparison_counting}, and \ref{tab:specialist_comparison_spatial_vqa}.
Compared with specialists trained on far larger task-specific data and compute, 
TARS remains competitive even with its much smaller adaptation budget (3B, 4B backbones trained on 1K source-task examples), 
all under a single shared interface across the three task types.
\begin{table}[ht]
    \centering
    \setlength{\aboverulesep}{0pt}
    \setlength{\belowrulesep}{0pt}
    \caption{Segmentation Performance on ReasonSeg, in GIoU.}
    \label{tab:specialist_comparison_segmentation}
    \renewcommand{\arraystretch}{1.1}
    \setlength{\tabcolsep}{5pt}
    \scalebox{0.8}{
        \begin{tabular}{ll|cc}
            \toprule
            \multicolumn{2}{l|}{Model} & ReasonSeg--Val & ReasonSeg--Test \\
            \midrule
            \rowcolor{gray!15}
            \multicolumn{4}{l}{\textit{Specialists}} \\
            \multicolumn{2}{l|}{OV-Seg~\citep{lai2024lisa}} & 28.5 & 26.1 \\
            \multicolumn{2}{l|}{SEEM~\citep{lai2024lisa}} & 25.5 & 24.3 \\
            \multicolumn{2}{l|}{Grounded-SAM~\citep{lai2024lisa}} & 26.0 & 21.3 \\
            \multicolumn{2}{l|}{LISA-7B-LLaVA1.5~\citep{lai2024lisa}} & 53.6 & 48.7 \\
            \multicolumn{2}{l|}{LISA-13B-LLaVA1.5~\citep{lai2024lisa}} & 57.7 & 53.8 \\
            \multicolumn{2}{l|}{Seg-Zero-3B~\citep{liu2025seg}} & 62.6 & 56.1 \\
            \multicolumn{2}{l|}{SAM-R1~\citep{huang2025samr1}} & {64.0} & {60.2} \\
            \midrule
            \rowcolor{gray!15}
            \multicolumn{4}{l}{\textit{Generalist VLMs}} \\
            \multicolumn{2}{l|}{Qwen2.5-VL-3B} & 54.5 & 47.6 \\
            \multicolumn{2}{l|}{Qwen2.5-VL-7B} & 56.9 & 52.1 \\
            \multicolumn{2}{l|}{Qwen3-VL-4B} & 64.9 & 64.8 \\
            \midrule
            \rowcolor{gray!15}
            \multicolumn{4}{l}{\textit{TARS (Ours)}} \\
            \multicolumn{1}{c|}{\textit{Backbone}} & \multicolumn{1}{c|}{\textit{Source Task}} & & \\
            \cmidrule{1-4}
            \multicolumn{1}{l|}{\multirow{2}{*}{Qwen2.5-VL-3B}} & Segmentation & 59.4 & 57.1 \\
            \multicolumn{1}{l|}{} & Counting & 56.9 & 55.4 \\
            \cmidrule{1-4}
            \multicolumn{1}{l|}{\multirow{2}{*}{Qwen3-VL-4B}} & Segmentation &  \textbf{70.3} & 66.6 \\
            \multicolumn{1}{l|}{} & Counting & 67.5 & \textbf{68.1} \\
            \bottomrule
        \end{tabular}

    }
\end{table}
\begin{table}[ht]
    \vspace{2mm}
    \setlength{\aboverulesep}{0pt}
    \setlength{\belowrulesep}{0pt}
    \caption{Counting accuracy on CountBench and ReasonCount.}
    \label{tab:specialist_comparison_counting}
    \renewcommand{\arraystretch}{1.1}
    \setlength{\tabcolsep}{8pt}
    \scalebox{0.8}{
        \begin{tabular}{ll|cc}
            \toprule
            \multicolumn{2}{l|}{Model} & CountBench & ReasonCount \\
            \midrule
            \rowcolor{gray!15}
            \multicolumn{4}{l}{\textit{Specialists}} \\
            \multicolumn{2}{l|}{CLIP-B/32~\citep{paiss2023teaching}} & 31.7 & - \\
            \multicolumn{2}{l|}{Counting-Aware CLIP~\citep{paiss2023teaching}} & 75.9 & - \\
            \midrule
            \rowcolor{gray!15}
            \multicolumn{4}{l}{\textit{Generalist VLMs}} \\
            \multicolumn{2}{l|}{Qwen2.5-VL-3B} & 72.5 & 14.0 \\
            \multicolumn{2}{l|}{Qwen2.5-VL-7B} & 76.0 & 17.5 \\
            \multicolumn{2}{l|}{Qwen3-VL-4B} & 90.4 & 17.0 \\
            \midrule
            \rowcolor{gray!15}
            \multicolumn{4}{l}{\textit{TARS (Ours)}} \\
            \multicolumn{1}{c|}{\textit{Backbone}} & \multicolumn{1}{c|}{\textit{Source Task}} & & \\
            \cmidrule{1-4}
            \multicolumn{1}{l|}{\multirow{2}{*}{Qwen2.5-VL-3B}} & Segmentation & 73.3 & 14.8 \\
            \multicolumn{1}{l|}{} & Counting & {76.6} & {20.5} \\
            \cmidrule{1-4}
            \multicolumn{1}{l|}{\multirow{2}{*}{Qwen3-VL-4B}} & Segmentation & 93.3 & 24.1 \\
            \multicolumn{1}{l|}{} & Counting & \textbf{94.7} & \textbf{30.1} \\
            \bottomrule
        \end{tabular}
    }
\end{table}
\begin{table}[ht]
    \vspace{2mm}
    \setlength{\aboverulesep}{0pt}
    \setlength{\belowrulesep}{0pt}
    \caption{Spatial VQA accuracy on EgoOrientBench and V*. For EgoOrientBench, we report the published \emph{Choose Avg.} score for each instruction-tuned specialist~\citep{jung2025isright}. We evaluate the generalist VLMs and TARS on a shared subset of 500 randomly sampled \emph{Choose} examples.}
    \label{tab:specialist_comparison_spatial_vqa}
    \renewcommand{\arraystretch}{1.1}
    \setlength{\tabcolsep}{10pt}
    \scalebox{0.8}{
        \begin{tabular}{ll|cc}
            \toprule
            \multicolumn{2}{l|}{Model} & EgoOrientBench & V* \\
            \midrule
            \rowcolor{gray!15}
            \multicolumn{4}{l}{\textit{Specialists}} \\
            \multicolumn{2}{l|}{mPLUG-Owl2-7B~\citep{jung2025isright}} & 28.5 & - \\
            \multicolumn{2}{l|}{InternVL2-4B~\citep{jung2025isright}} & 31.4 & - \\
            \multicolumn{2}{l|}{LLaVA-1.5-7B~\citep{jung2025isright}} & 33.7 & - \\
            \multicolumn{2}{l|}{LLaVA-1.5-7B~\citep{wu2024v}} & - & 48.7 \\
            \multicolumn{2}{l|}{SEAL~\citep{wu2024v}} & - & {75.4} \\
            \midrule
            \rowcolor{gray!15}
            \multicolumn{4}{l}{\textit{Generalist VLMs}} \\
            \multicolumn{2}{l|}{Qwen2.5-VL-3B} & $28.2$ & 70.7\\
            \multicolumn{2}{l|}{Qwen2.5-VL-7B} & $37.6$ & 70.2 \\
            \multicolumn{2}{l|}{Qwen3-VL-4B} & $38.4$ & 83.8 \\
            \midrule
            \rowcolor{gray!15}
            \multicolumn{4}{l}{\textit{TARS (Ours)}} \\
            \multicolumn{1}{c|}{\textit{Backbone}} & \multicolumn{1}{c|}{\textit{Source Task}} & & \\
            \cmidrule{1-4}
            \multicolumn{1}{l|}{\multirow{2}{*}{Qwen2.5-VL-3B}} & Segmentation & $36.8$ & 72.8 \\
            \multicolumn{1}{l|}{} & Counting & ${37.8}$ & 73.3 \\
            \cmidrule{1-4}
            \multicolumn{1}{l|}{\multirow{2}{*}{Qwen3-VL-4B}} & Segmentation & $48.0$ & \textbf{87.4} \\
            \multicolumn{1}{l|}{} & Counting & $\mathbf{53.8}$ & {84.8} \\
            \bottomrule
        \end{tabular}
    }
\end{table}

\section{Controlled Experiments and Ablations}

\subsection{Details for Controlled Mechanism Experiments}
\label{sec:control_details}

This section collects the implementation details for the main-paper control analyses.
All controls use the same Qwen2.5-VL-3B backbone and evaluation setup as TARS, 
and each trained variant (rows C--H) uses the same source-task budget of 1K RefCOCOg examples.

\paragraph{Few-shot prompting control (ID: B).}
For the few-shot prompt subtask control, we use 2-shot in-context examples generated by GPT.
The same fixed examples are used for every evaluation sample within each task, and no evaluation examples are used as demonstrations.
This control tests whether letting the model use the same subtask library at inference time is sufficient without updating the policy.

\paragraph{Structured-SFT control (ID: D).}
This control tests whether supervised imitation of structured reasoning is sufficient without RL. 
We use GPT-4o as an external teacher: prompted with the subtask library and ground truth answer, 
it generates a structured reasoning trace for each source-task example that uses the typed subtasks and ends in the final answer. 
We then fine-tune the same base model on these traces.
The model therefore acquires the subtask library without RL, and it underperforms TARS, 
showing that imitating structured traces, even from a strong external teacher, does not recover RL-based assembly.

\paragraph{Subtask-format-reward-only GRPO control (ID: F).}
Subtask-format-reward-only GRPO keeps the structural formatting objective but removes ground-truth supervision (answer accuracy reward).
This control tests whether TARS can be reduced to syntactic compliance with the typed output schema.
Subtask-format-reward-only GRPO obtains 45.3/44.1 GIoU on ReasonSeg val/test and 51.9 CountBench accuracy. 
The substantial drop from TARS confirms that syntactic structure without semantic task pressure is insufficient.

\paragraph{Answer-accuracy-reward-only GRPO control (ID: G).}
Answer-accuracy-reward-only GRPO keeps the same task-decomposition output schema but optimizes only final answer accuracy.
This control keeps the typed output schema and the final-answer reward, but removes the subtask-format reward.
Answer-accuracy-reward-only GRPO obtains 59.4/57.9 GIoU on ReasonSeg val/test and 61.5 CountBench accuracy. 
The result shows that final-answer reward alone can recover strong segmentation-side performance, but it does not match the robust counting transfer achieved by TARS.

\subsection{Controlled Mechanism Experiments in the Counting Direction}
\begin{table}[!htbp]
    \centering
    \setlength{\aboverulesep}{0pt}
    \setlength{\belowrulesep}{0pt}
    \caption{Controlled comparisons with 1K PixMo-Point as the source dataset. All RL variants share the reasoning-format reward. Sub.\ and Ans.\ denote the subtask-format and answer-accuracy rewards. H is the full TARS model.}
    \label{tab:controls_counting}
    \renewcommand{\arraystretch}{1.1}
    \setlength{\tabcolsep}{6.5pt}
    \scalebox{0.8}{
    \begin{tabular}{c|c|c|cc|ccc}
            \toprule
            \multirow{2}{*}{ID} & \multirow{2}{*}{\shortstack{Subtask\\Library}} & \multirow{2}{*}{Train} &
            \multicolumn{2}{c|}{Reward} & \multirow{2}{*}{CountBench} &
            \multicolumn{2}{c}{ReasonSeg} \\
            \cmidrule(lr){4-5} \cmidrule(lr){7-8}
            & & & Sub. & Ans. &   & Val & Test \\
            \midrule
            A & -- & none & -- & -- & 72.5 & 54.5 & 47.6 \\
            B & \checkmark & none & -- & -- & 19.1 & 21.1 & 16.4 \\
            \midrule
            C & -- & SFT & -- & -- & 72.1 & 55.3 & 47.6 \\
            D & \checkmark & SFT & -- & -- & 71.1 & 46.2 & 43.2 \\
            \midrule
            E & -- & RL & -- & \checkmark & \textbf{77.8} & 35.9 & 36.6 \\
            F & \checkmark & RL & \checkmark & -- & 39.5 & 48.9 & 46.3 \\
            G & \checkmark & RL & -- & \checkmark & 74.7 & 52.2 & 46.9 \\
            \midrule
            \rowcolor{Green!6}
            H & \checkmark & RL & \checkmark & \checkmark & 76.6 & \textbf{56.9} & \textbf{55.4} \\
            \bottomrule
    \end{tabular}
    }
\end{table}
To complement Table 3 in the main paper, we repeat the controlled mechanism experiments using PixMo-Point 1K training data, and report the results in Table~\ref{tab:controls_counting}. 

With counting as the source task and segmentation as the target,
we observe the same overall pattern as in the main paper.
Under the typed interface, subtask-format feedback alone yields poor counting accuracy,
while answer feedback alone improves counting but leaves segmentation performance below the pretrained baseline on both ReasonSeg splits.
TARS couples the two signals and improves on the pretrained model in both counting and segmentation.
Taken together, the controls in both training directions highlight the complementary roles of the typed library, subtask-format feedback, and final-answer supervision in learning subtask assemblies that transfer across tasks.

\subsection{Additive vs. multiplicative reward structure analysis.}
\begin{table}[ht]
    \centering
    \setlength{\aboverulesep}{0pt}
    \setlength{\belowrulesep}{0pt}
    \caption{Ablation of additive and multiplicative reward structure.}
    \label{tab:reward_coupling}
    \renewcommand{\arraystretch}{1.1}
    \setlength{\tabcolsep}{4pt}
    \scalebox{0.8}{
        \begin{tabular}{l|cc|c}
            \toprule
            \multirow{2}{*}{Reward Structure} & ReasonSeg-val & ReasonSeg-test & CountBench \\
            & (GIoU) & (GIoU) & (Acc) \\
            \midrule
            Additive              & 57.5          & 55.7          & 65.4          \\
            Multiplicative (Ours) & \textbf{59.4} & \textbf{57.1} & \textbf{73.3} \\
            \bottomrule
        \end{tabular}
    }
\end{table}
We additionally compare our multiplicative objective, 
\(r_{\mathrm{reasoning}} + r_{\mathrm{subtask}}r_{\mathrm{answer}}\), 
against an additive variant, 
\(r_{\mathrm{reasoning}} + r_{\mathrm{subtask}} + r_{\mathrm{answer}}\) in Table~\ref{tab:reward_coupling}. 
Both are trained on RefCOCOg and evaluated on ReasonSeg and CountBench. 
Multiplicative coupling ties the reward for subtask assembly to answer quality, 
encouraging the policy to learn which combinations of subtasks help solve the task.
The resulting model outperforms the additive variant on both ReasonSeg splits,
with a larger gain of 7.9 points on CountBench.

\subsection{Hyperparameter sensitivity analysis}
\begin{table}[ht]
    \centering
    \setlength{\aboverulesep}{0pt}
    \setlength{\belowrulesep}{0pt}
    \caption{Ablation study on $\alpha$ and $\beta$. Models are trained on RefCOCOg and evaluated on ReasonSeg and CountBench.}
    \label{tab:hyperparameter_ablation}
    \renewcommand{\arraystretch}{1.1}
    \setlength{\tabcolsep}{18pt}
    \scalebox{0.8}{
        \begin{tabular}{cc|c|c}
            \toprule
            \multirow{2}{*}{$\alpha$} & \multirow{2}{*}{$\beta$} & ReasonSeg-val & CountBench \\
            & & (GIoU) & (Acc) \\
            \midrule
            0.3 & 0.9 & 56.9 & 64.5 \\
            \rowcolor{gray!15} 0.5 & 0.9 & \textbf{59.4} & \textbf{73.3} \\
            0.7 & 0.9 & 53.3 & 67.0 \\
            \midrule
            0.5 & 0.5 & 56.9 & 68.2 \\
            \rowcolor{gray!15} 0.5 & 0.9 & \textbf{59.4} & \textbf{73.3} \\
            0.5 & 1.0 & 58.2 & 55.8 \\
            \bottomrule
        \end{tabular}
    }
\end{table}
We study the exploration bonus $\alpha$ and repetition penalty $\beta$ of the subtask-format reward (Table~\ref{tab:hyperparameter_ablation}). 
For $\alpha$, a low value gives insufficient decomposition while a high value produces unnecessarily long reasoning chains; 
both extremes degrade performance.
For $\beta$, $\beta=0.9$ performs best: higher values (toward 1) fail to discourage redundancy, 
while lower values over-penalize the reuse of essential subtasks.

\subsection{Dataset Scale}
\begin{table}[ht]
    \centering
    \setlength{\aboverulesep}{0pt}
    \setlength{\belowrulesep}{0pt}
    \caption{Effect of training dataset size (RefCOCOg) on evaluation benchmark performances (ReasonSeg and CountBench).}
    \label{tab:data_scaling}
    \renewcommand{\arraystretch}{1.1}
    \setlength{\tabcolsep}{3pt}
    \scalebox{0.8}{
        \begin{tabular}{c|cc|c|c}
            \toprule
            \multirow{2}{*}{Dataset Size} & ReasonSeg-val & ReasonSeg-test & CountBench & \multirow{2}{*}{Average} \\
            & (GIoU) & (GIoU) & (Acc) \\
            \midrule
            250 & 56.1 & 52.5 & 68.4 & 59.0 \\
            500 & 59.3 & 56.0 & 72.7 & 62.7 \\
            1000 & 59.4 & 57.1 & 73.3 & 63.3 \\
            4000 & 59.7 & 56.1 & 78.6 & 64.8 \\
            \bottomrule
        \end{tabular}
    }
\end{table}
\paragraph{TARS benefits from data scaling.}
We conducted scaling experiments to investigate the impact of training dataset (RefCOCOg) size on model performance. 
As demonstrated in Table~\ref{tab:data_scaling}, overall performance improves consistently as the dataset scales up, indicating the robustness of our training approach to data scaling. 
The scaling uses RefCOCOg subsets from 250 to 4K examples, with the 4K set containing the default 1K set and the remaining training settings held fixed across budgets.
We use 1,000 samples as the primary setting in the main paper to keep all controlled method comparisons under the same source-data budget.

\paragraph{TARS still outperforms baselines with additional data.}
\begin{table}[ht]
    \centering
    \setlength{\aboverulesep}{0pt}
    \setlength{\belowrulesep}{0pt}
    \caption{Controlled 4K RefCOCOg baseline comparison. Models are trained on 4K RefCOCOg source-task examples and evaluated on both source-task segmentation and transfer-task counting benchmarks.}
    \label{tab:fourk_controlled_baselines}
    \renewcommand{\arraystretch}{1.1}
    \setlength{\tabcolsep}{8pt}
    \scalebox{0.8}{
        \begin{tabular}{l|cc|c}
            \toprule
            \multirow{2}{*}{Method} & ReasonSeg-val & ReasonSeg-test & CountBench \\
            & (GIoU) & (GIoU) & (Acc) \\
            \midrule
            SFT & 50.1 & 46.2 & 73.3 \\
            VCoT (RL) & 58.5 & 54.8 & 51.3 \\
            TARS & \textbf{59.7} & \textbf{56.1} & \textbf{78.6} \\
            \bottomrule
        \end{tabular}
    }
\end{table}
To test whether the transfer advantage is an artifact of the default 1K low-data regime, 
we additionally compare SFT, VCoT (RL), and TARS after training each method on 4K RefCOCOg source-task examples.
All methods use the same source task and are evaluated on ReasonSeg and CountBench.
As shown in Table~\ref{tab:fourk_controlled_baselines}, 
TARS maintains the best average performance at 4K and substantially improves CountBench transfer relative to VCoT (RL).

\section{Additional Analyses}

\subsection{Analysis on the usage of subtasks}
\begin{figure}[ht]
    \centering
    \begin{subfigure}[b]{0.42\textwidth}
        \centering
        \hspace*{-7mm}
        \includegraphics[width=\textwidth]{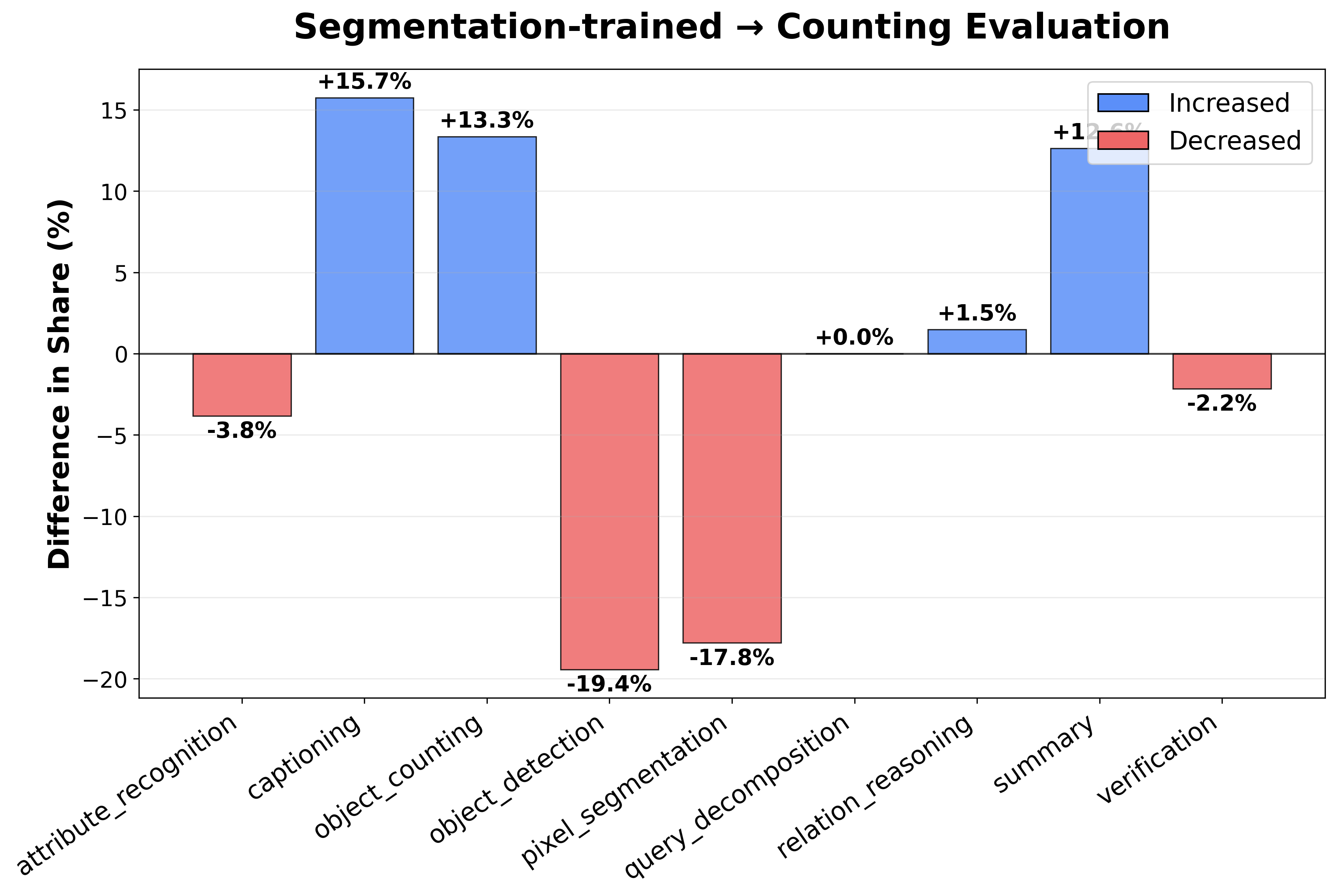}
        \caption{Segmentation to counting transfer.}
        \label{fig:subtask_usage_refcoco}
    \end{subfigure}
    \vspace{2mm}
    \begin{subfigure}[b]{0.42\textwidth}
        \centering
        \hspace*{-7mm}
        \includegraphics[width=\textwidth]{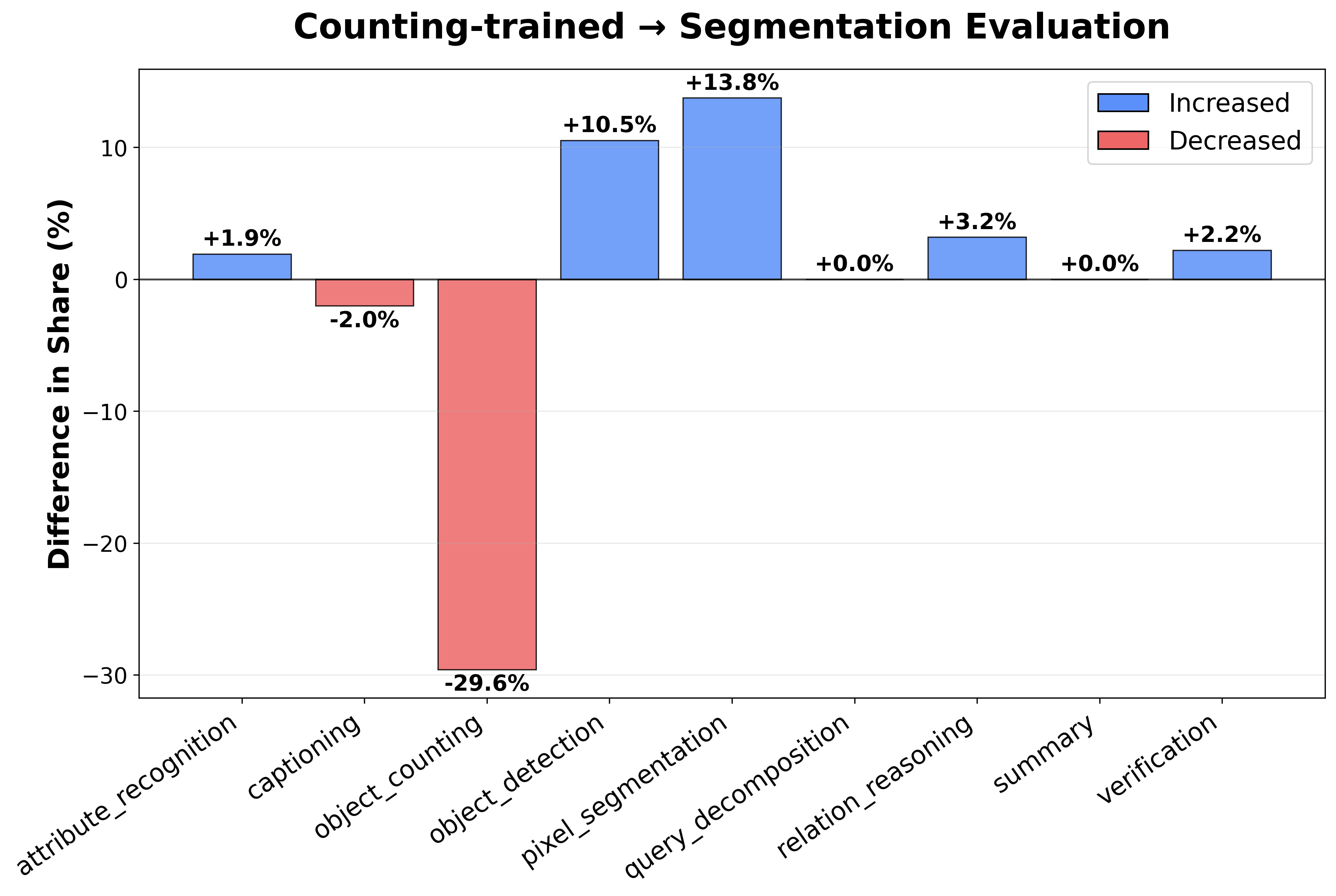}
        \caption{Counting to segmentation transfer.}
        \label{fig:subtask_usage_pixmo}
    \end{subfigure}
    \caption{Normalized per-subtask usage difference from source task to target task evaluation. Each panel keeps the trained model fixed and bars show target-minus-source differences in percentage points.}
    \label{fig:subtask_usage}
\end{figure}
For each source and target task evaluation, 
we compute each subtask's normalized execution share $p_d(k)=\mathrm{count}_d(k)/\sum_j \mathrm{count}_d(j)$ 
and report the change $\Delta_k=p_{\mathrm{target}}(k)-p_{\mathrm{source}}(k)$ in percentage points; 
the main paper reports grouped averages, and the full per-subtask plots appear in Figure~\ref{fig:subtask_usage}.

Figure~\ref{fig:subtask_usage} shows domain-conditioned changes in subtask composition. 
When the RefCOCOg-trained model is evaluated on counting, it uses \texttt{object\_counting} and \texttt{captioning} more often; 
when the PixMo-Point-trained model is evaluated on segmentation, it increases \texttt{pixel\_segmentation} and \texttt{object\_detection}. 
These shifts support the controlled transfer claim by showing that the source-trained policy changes its intermediate computation under a target benchmark, rather than using a fixed trace template. 
The following knockout analysis tests the complementary question of whether access to each subtask group is functionally useful at inference time.

\subsection{Inference-Time Subtask Group Knockout}
\label{sec:subtask_group_knockout}

To measure how much each subtask group contributes to transfer,
we remove one group at a time from the inference library while keeping the trained checkpoint fixed.

The usage-shift analysis above measures how often the trained model selects each subtask group across source and target domains.
We further test whether these groups are functionally used at inference time by removing one group from the available library while keeping the trained checkpoint fixed.
The results explain whether transfer performance relies on access to the typed scene-level-understanding, object-level-understanding, object-grounding, and reasoning-control groups at inference time.
\begin{table}[t]
    \centering
    \setlength{\aboverulesep}{0pt}
    \setlength{\belowrulesep}{0pt}
    \caption{Inference-time subtask group knockout. We keep the trained TARS checkpoint fixed and remove one subtask group from the inference library; entries are the drop (in points) from full TARS on each benchmark, split by source training task.}
    \label{tab:subtask_group_knockout}
    \renewcommand{\arraystretch}{1.1}
    \setlength{\tabcolsep}{8.5pt}
    \scalebox{0.8}{
        \begin{tabular}{l|cc|c}
            \toprule
            \multirow{2}{*}{Removed group} & \multicolumn{2}{c|}{$\Delta$ ReasonSeg} & \multirow{2}{*}{$\Delta$ CountBench} \\
            & Val & Test & \\
            \midrule
            \multicolumn{4}{l}{\textit{Segmentation-trained}} \\
            $-$ Scene-level understanding & $-2.1$ & $-3.6$ & $-7.1$ \\
            $-$ Object-level understanding & $-4.5$ & $-3.7$ & $-4.5$ \\
            $-$ Object grounding & $-7.1$ & $-8.4$ & $-13.4$ \\
            $-$ Reasoning control & $-5.2$ & $-3.0$ & $-4.9$ \\
            \midrule
            \multicolumn{4}{l}{\textit{Counting-trained}} \\
            $-$ Scene-level understanding & $-1.4$ & $-2.0$ & $-5.9$ \\
            $-$ Object-level understanding & $-3.4$ & $-4.0$ & $-3.9$ \\
            $-$ Object grounding & $-2.6$ & $-5.8$ & $-4.7$ \\
            $-$ Reasoning control & $-0.4$ & $-1.5$ & $-4.9$ \\
            \bottomrule
        \end{tabular}
    }
\end{table}

Table~\ref{tab:subtask_group_knockout} shows that removing any group generally degrades transfer performance under both source-task training regimes.
The largest drops appear when removing object grounding for the segmentation-trained model, especially on CountBench, 
suggesting that transferred counting still depends on localized visual evidence rather than only answer-format learning.
Removing scene-level understanding and reasoning-control groups also hurts CountBench, 
while removing object-level understanding consistently reduces ReasonSeg performance.
Together with the usage-shift analysis, these results support the interpretation that TARS uses the typed library as a functional inference interface for transfer, 
rather than merely producing structured-looking traces.

\subsection{Subtask Plausibility Analysis}

\paragraph{Evaluation protocols.}
We conduct a diagnostic analysis of intermediate-step plausibility to examine whether generated subtasks are semantically plausible rather than only well-formatted.
We use GPT-4o~\citep{hurst2024gpt} to evaluate typed TARS subtask outputs and free-form VCoT (RL) sentences.
For TARS, we parse reasoning chains into individual typed subtask executions and prompt GPT-4o with the image, question, ground-truth answer, final prediction, and parsed subtask output.
We also analyze the VCoT (RL) baseline for comparison. 
For the free-form VCoT (RL) baseline, which has no typed structure, 
we split each reasoning chain into sentences, then apply the same per-step judgment to each sentence,
and report its sentence-level plausibility. 

\paragraph{Typed subtask outputs are more semantically grounded than free-form reasoning.}
As Table~\ref{tab:subtask_validity} shows, GPT-4o judges 68.4\% of TARS subtask outputs
to be semantically plausible, 
a higher rate than the 63.4\% observed for sentences generated by free-form VCoT (RL).
This result suggests that TARS generates semantically valid intermediate reasoning traces,
not just well-formatted, irrelevant outputs.
To check the judge itself, we manually audited 100 of its TARS subtask judgments and found 84.0\% human--GPT agreement (Cohen's $\kappa=0.59$).
\begin{table}[ht]
    \centering
    \setlength{\aboverulesep}{0pt}
    \setlength{\belowrulesep}{0pt}
    \caption{GPT-4o plausibility diagnostic for intermediate steps. TARS rows give the fraction of typed subtask steps judged plausible per subtask; the VCoT (RL) row is the sentence-level rate for the free-form reasoning baseline. Both models are RefCOCOg-trained and evaluated on CountBench.}
    \label{tab:subtask_validity}
    \renewcommand{\arraystretch}{1.1}
    \setlength{\tabcolsep}{30pt}
    \scalebox{0.8}{
        \begin{tabular}{l|c}
            \toprule
            Subtask & Plausibility (\%) \\
            \midrule
            Query decomposition & 100.0 \\
            Object detection & 77.0 \\
            Pixel segmentation & 77.8 \\
            Attribute recognition & 58.2 \\
            Captioning & 64.3 \\
            Relation reasoning & 59.6 \\
            Object counting & 77.4 \\
            Verification & 67.7 \\
            Summary & 74.0 \\
            \midrule
            VCoT (RL), sentence-level & 63.4 \\
            \midrule
            TARS average & \textbf{68.4} \\
            \bottomrule
        \end{tabular}
    }
\end{table}

\paragraph{Final-answer feedback provides indirect supervision for subtask execution.}
TARS receives no direct supervision on the content of intermediate subtask outputs:
the subtask reward checks only their format, leaving final-answer accuracy as the only signal related to their semantics.
We therefore examine whether the semantic validity of subtask outputs nevertheless follows task difficulty and answer correctness,
by stratifying the GPT-4o audit above by ground-truth count in Table~\ref{tab:semantic_difficulty}.
As the count increases, semantic validity declines together with final-answer accuracy.
Moreover, GPT-4o judges 88.7\% of subtask outputs in correct-answer traces to be semantically valid, 
compared with only 17.9\% in incorrect-answer traces.
Semantic validity of the subtask outputs is thus strongly correlated with both task difficulty and final-answer correctness.
Consequently, rewarding correct answers under GRPO also tends to favor traces with semantically valid subtask outputs,
providing indirect supervision for subtask content without step-level annotations.
\begin{table}[!htbp]
    \centering
    \setlength{\aboverulesep}{0pt}
    \setlength{\belowrulesep}{0pt}
    \caption{GPT-4o audit stratified by difficulty and final-answer correctness.}
    \vspace{-3mm}
    \label{tab:semantic_difficulty}
    \renewcommand{\arraystretch}{1.1}
    \setlength{\tabcolsep}{16pt}
    \scalebox{0.8}{
    \begin{tabular}{l|c|c}
            \toprule
            Stratum & Final accuracy & Semantic-valid \\
            \midrule
            GT count 2--3 & 91.3 & 87.8 \\
            GT count 4--6 & 81.1 & 72.5 \\
            GT count 7--10 & 50.0 & {52.6} \\
            \midrule
            Answer correct & 100.0 & 88.7 \\
            Answer incorrect & 0.0 & {17.9} \\
            \bottomrule
    \end{tabular}
    }
\end{table}

\paragraph{GPT evaluation prompts.}
Here we provide the exact prompt used to evaluate subtask plausibility with GPT-4o:
\begin{promptbox}[title=Subtask Plausibility Evaluation Prompt]
    You are an expert evaluator for a Vision-Language Model's reasoning trace.\\
    Given one image, the question, ground-truth answer, the model's final prediction, and the parsed reasoning steps (grouped by subtask tags), evaluate each step for factual correctness and usefulness.\\
    Instructions:\\
    - Judge each numbered step independently, but consider the global context (image + question + GT + final prediction).\\
    - If a step includes a subtask output like \verb|<object_detection>| or \verb|<object_counting>| with JSON, verify the payload matches the image (e.g., counts, classes, attributes, locations) at a high level. Perfect pixel accuracy is not required; focus on semantic correctness.\\
    - Label each step as "correct" or "incorrect" and provide a brief justification (max ~20 words). If uncertain, choose the best judgment from the image.\\
    Return a strict JSON object with this schema:\\
    \{\{
    "evaluation": [
        \{\{
        "step\_index": \verb|<int>|,
        "evaluation": "correct" | "incorrect",
        "justification": \verb|<string>|
        \}\}, ...
    ]
    \}\}\\
    Question: \{question\}\\
    Ground Truth Answer: \{gt\}\\
    Model Predicted Answer: \{pred\}\\
    Parsed Reasoning Steps:\\
    \{steps\_block\}
\end{promptbox}
For the VCoT (RL) baseline, we evaluate the plausibility of each sentence in the reasoning chain using the following prompt:
\begin{promptbox}[title=VCoT (RL) Sentence Plausibility Evaluation Prompt]
    You are an expert evaluator for a Vision-Language Model's reasoning trace.\\
    Given one image, the question, ground-truth answer, the model's final prediction, and the parsed reasoning sentences (CoT without tags), evaluate each sentence for factual correctness and usefulness.\\
    Instructions:\\
    - Judge each numbered sentence independently, but consider the global context (image + question + GT + final prediction).\\
    - For each sentence, decide if it's factually correct with respect to the image and whether it is relevant/helpful for solving the problem.\\
    - Label each sentence as "correct" or "incorrect" and provide a brief justification (max ~20 words). If uncertain, choose the best judgment from the image.\\
    Return a strict JSON object with this schema:\\
    \{\{
    "evaluation": [
        \{\{
        "step\_index": \verb|<int>|,
        "evaluation": "correct" | "incorrect",
        "justification": \verb|<string>|
        \}\}, ...
    ]
    \}\}\\
    Question: \{question\}\\
    Ground Truth Answer: \{gt\}\\
    Model Predicted Answer: \{pred\}\\
    Parsed Reasoning Steps:\\
    \{steps\_block\}
\end{promptbox}

\subsection{Cross-Task Transfer During Training}
\begin{figure}[ht]
    \centering
    \begin{subfigure}[b]{0.42\textwidth}
        \centering
        \includegraphics[width=\textwidth]{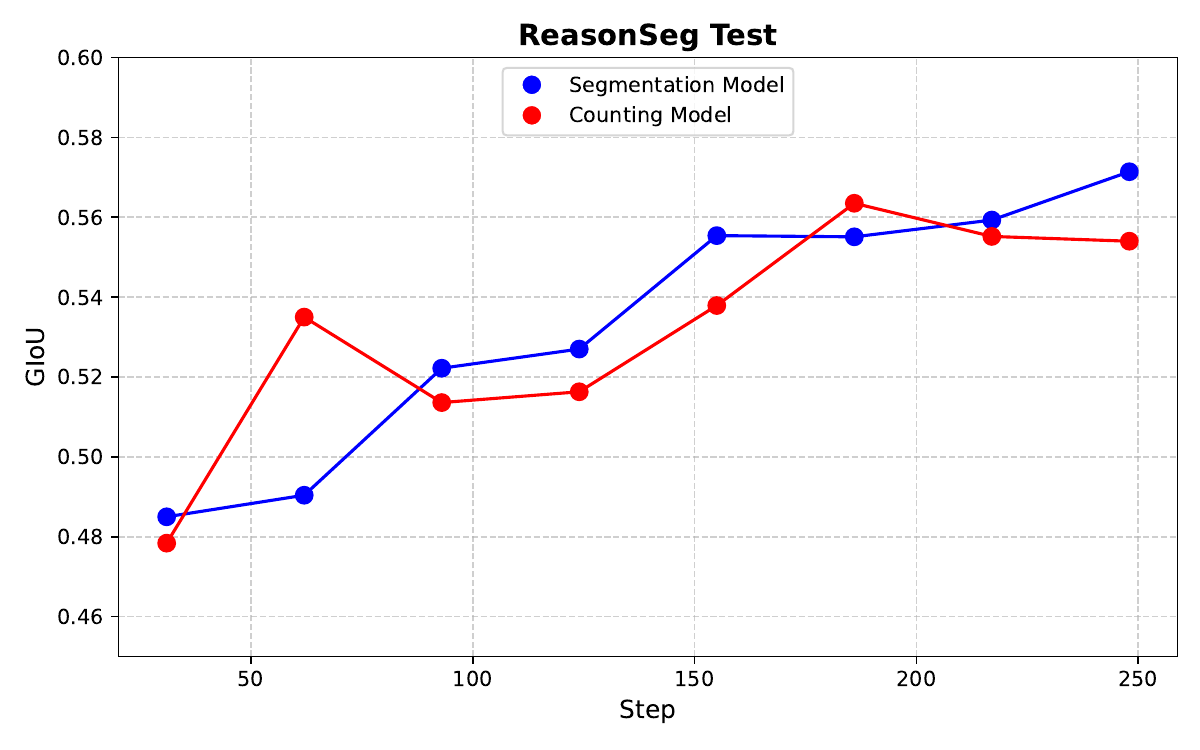}
        \caption{ReasonSeg performance progress.}
        \label{fig:training_dynamics_reasonseg_supp}
    \end{subfigure}
    \vspace{2mm}
    \begin{subfigure}[b]{0.42\textwidth}
        \centering
        \includegraphics[width=\textwidth]{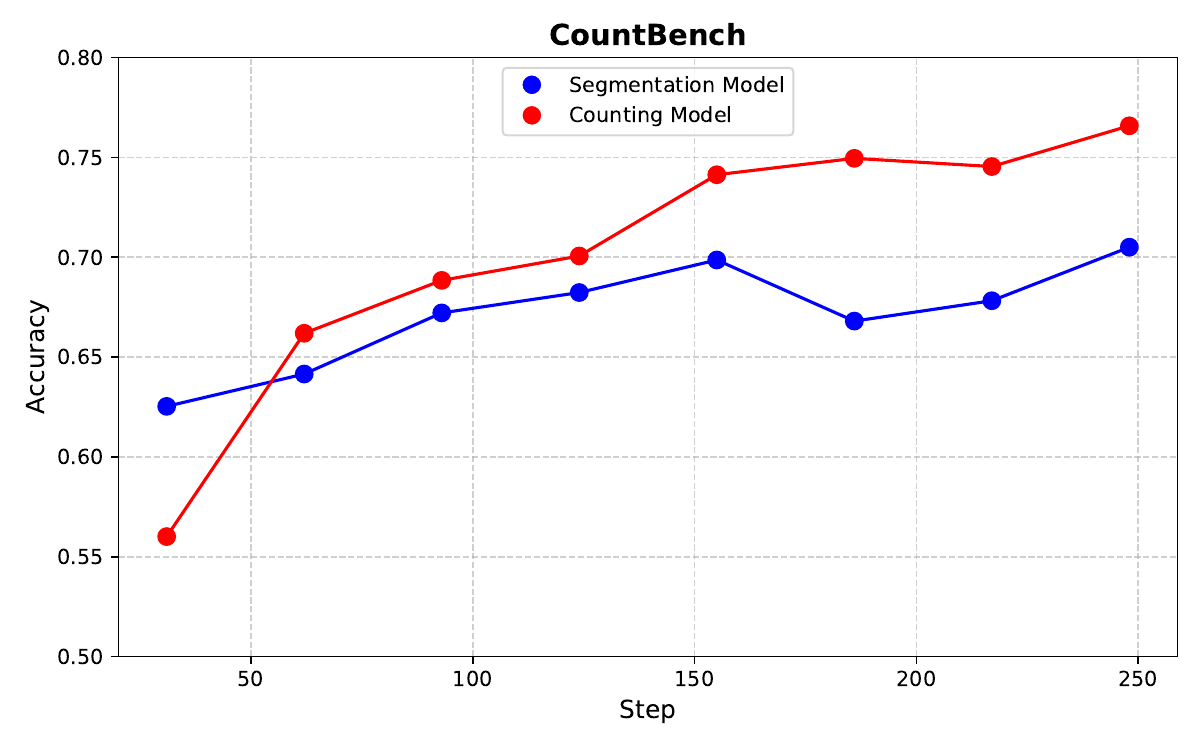}
        \caption{CountBench performance progress.}
        \label{fig:training_dynamics_countbench_supp}
    \end{subfigure}
    \caption{Source- and target-task performance through training; target-task performance improves together with the source task, indicating transfer that emerges during training.}
    \label{fig:learning_curves}
\end{figure}

We track both source-task and target-task performance through training (Figure~\ref{fig:learning_curves}). 
As source-task training progresses, target-task performance rises alongside it rather than being traded off, indicating that cross-task transfer emerges naturally over the course of training.

\subsection{Qualitative example on ReasonSeg}
\begin{figure*}[!t]
    \centering
    \includegraphics[width=\textwidth]{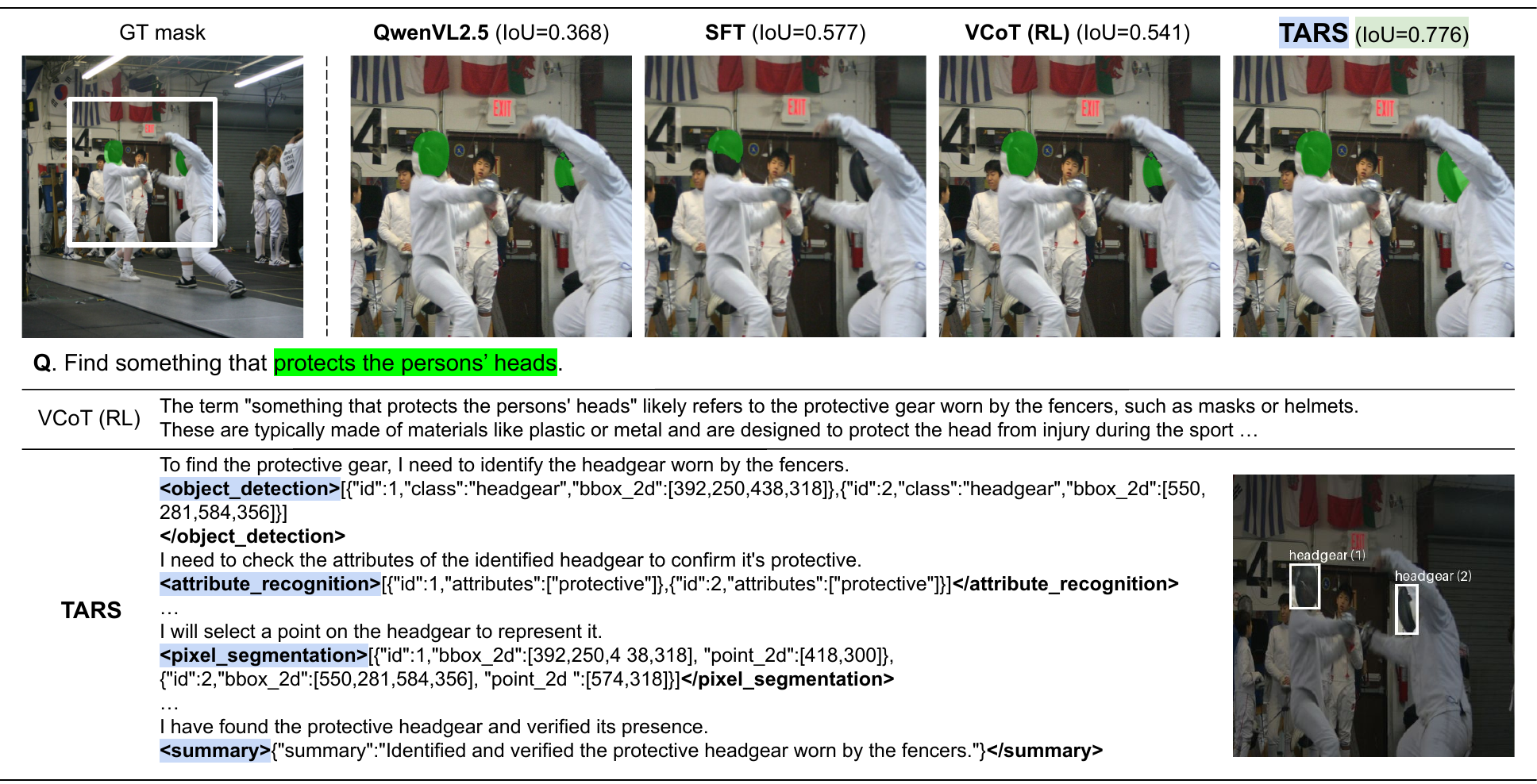}
    \caption{{ReasonSeg execution example. TARS combines semantic interpretation, object grounding, attribute recognition, and pixel-level localization to resolve the referred object.}}
    \label{fig:qualitative_segmentation}
\end{figure*}

Figure~\ref{fig:qualitative_segmentation} shows how TARS
assembles reusable subtasks to resolve a referring segmentation query.
It combines object grounding and attribute recognition to identify
the protective headgear, then uses pixel-level localization to locate
the referred objects.
The resulting chain is semantically coherent and makes the intermediate
reasoning traceable, consistent with the plausibility analysis above.

\subsection{Learning Curves During RL Training}
\label{sec:reward_learning_curves} 

\begin{figure*}[ht]
    \centering
    \begin{minipage}{0.45\textwidth}
        \centering
        Total Reward \\
    \includegraphics[trim={0 3cm 0 10cm}, clip, width=0.84\linewidth]{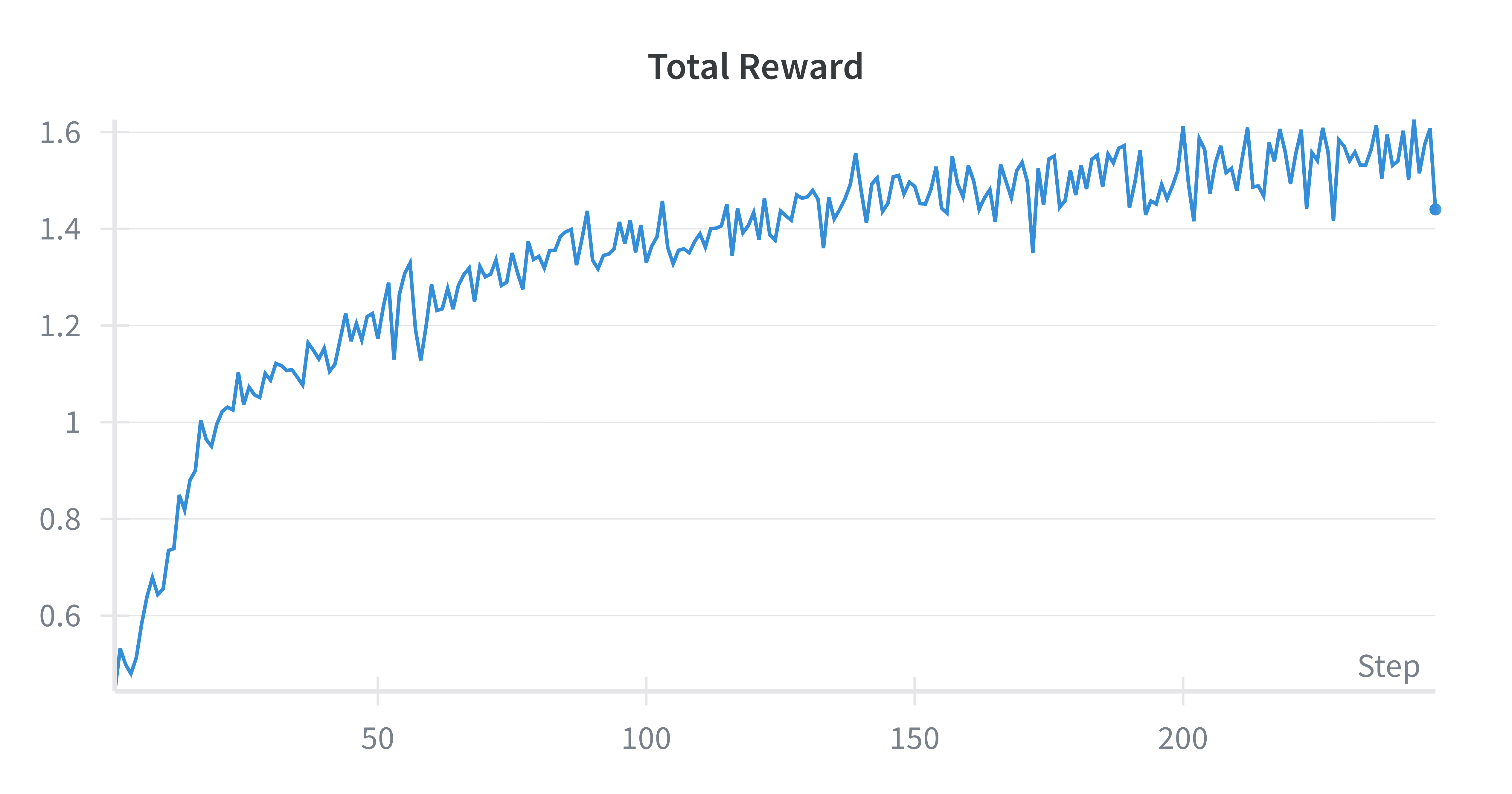}
    \end{minipage}
    \hfill
    \begin{minipage}{0.45\textwidth}
        \centering
        Total Reward \\
    \includegraphics[trim={0 3cm 0 10cm}, clip, width=0.84\linewidth]{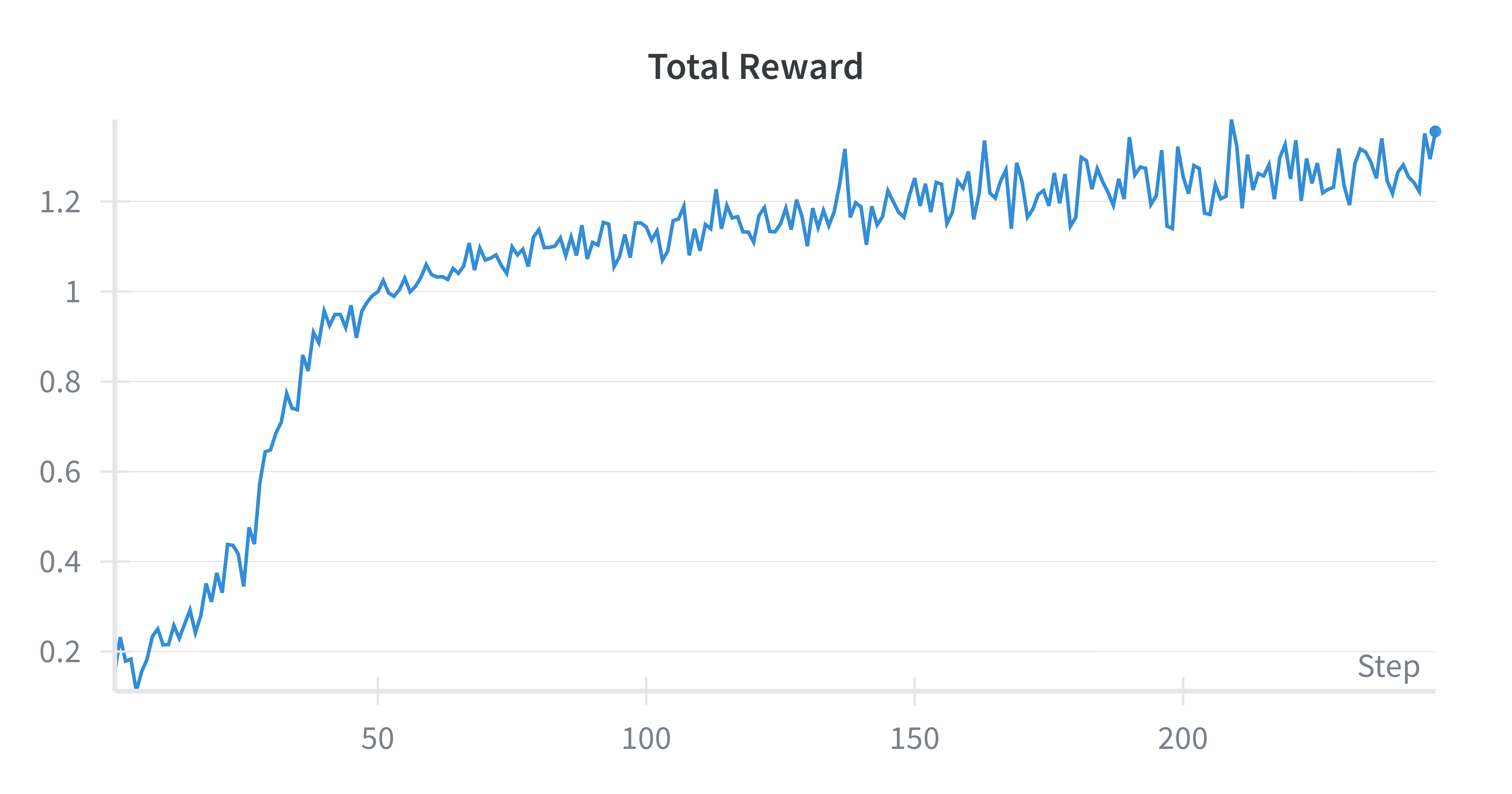} 
    \end{minipage}
    \vspace{1.5mm}
    \begin{minipage}{0.45\textwidth}
        \centering
        Reasoning Format Reward \\
    \includegraphics[trim={0 3cm 0 11cm}, clip, width=0.84\linewidth]{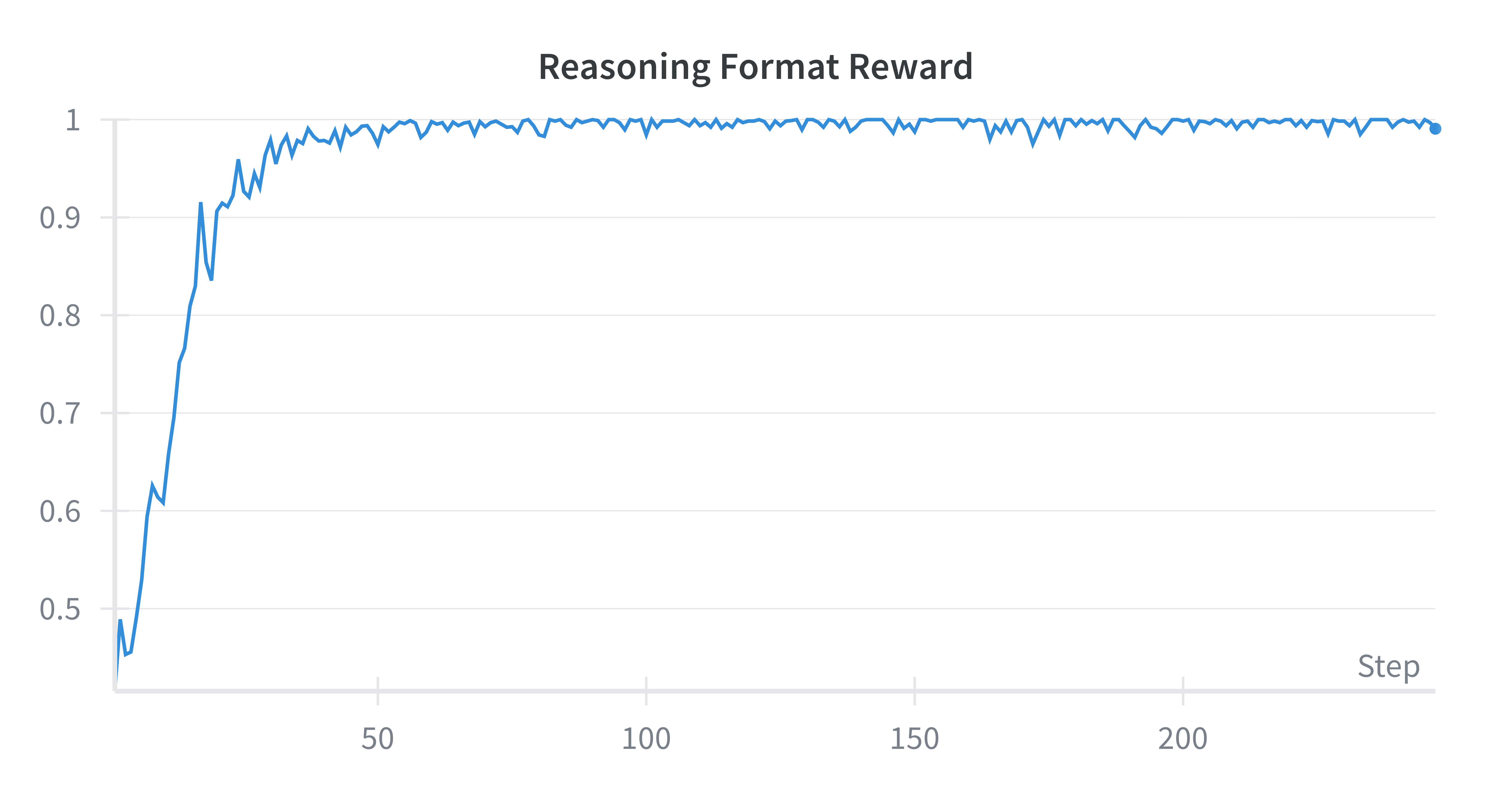}
    \end{minipage}
    \hfill
    \begin{minipage}{0.45\textwidth}
        \centering
        Reasoning Format Reward \\
    \includegraphics[trim={0 3cm 0 11cm}, clip, width=0.84\linewidth]{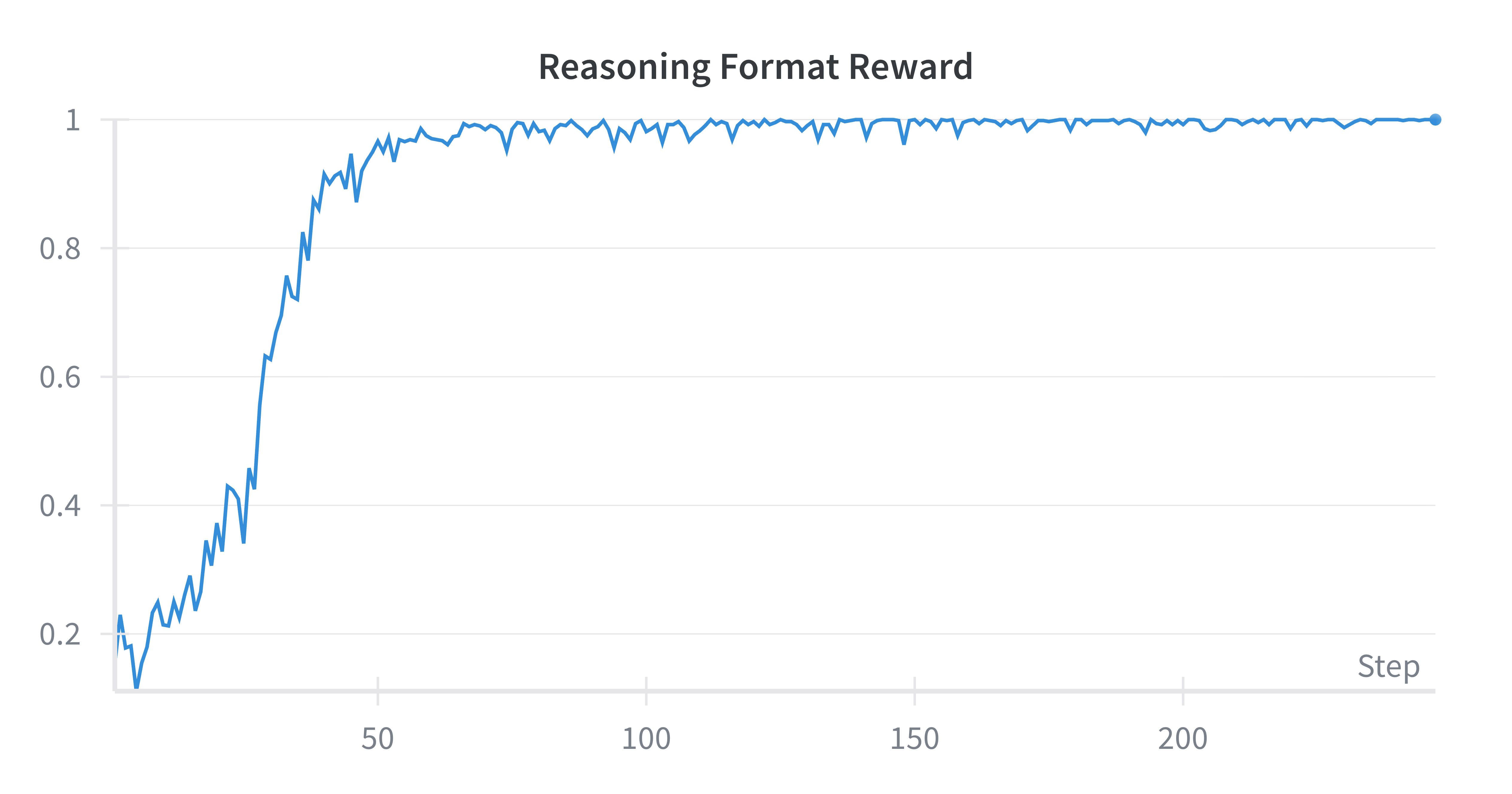}
    \end{minipage}
    \vspace{1.5mm}
    \begin{minipage}{0.45\textwidth}
        \centering
        Answer Accuracy Reward \\
    \includegraphics[trim={0 3cm 0 10cm}, clip, width=0.84\linewidth]{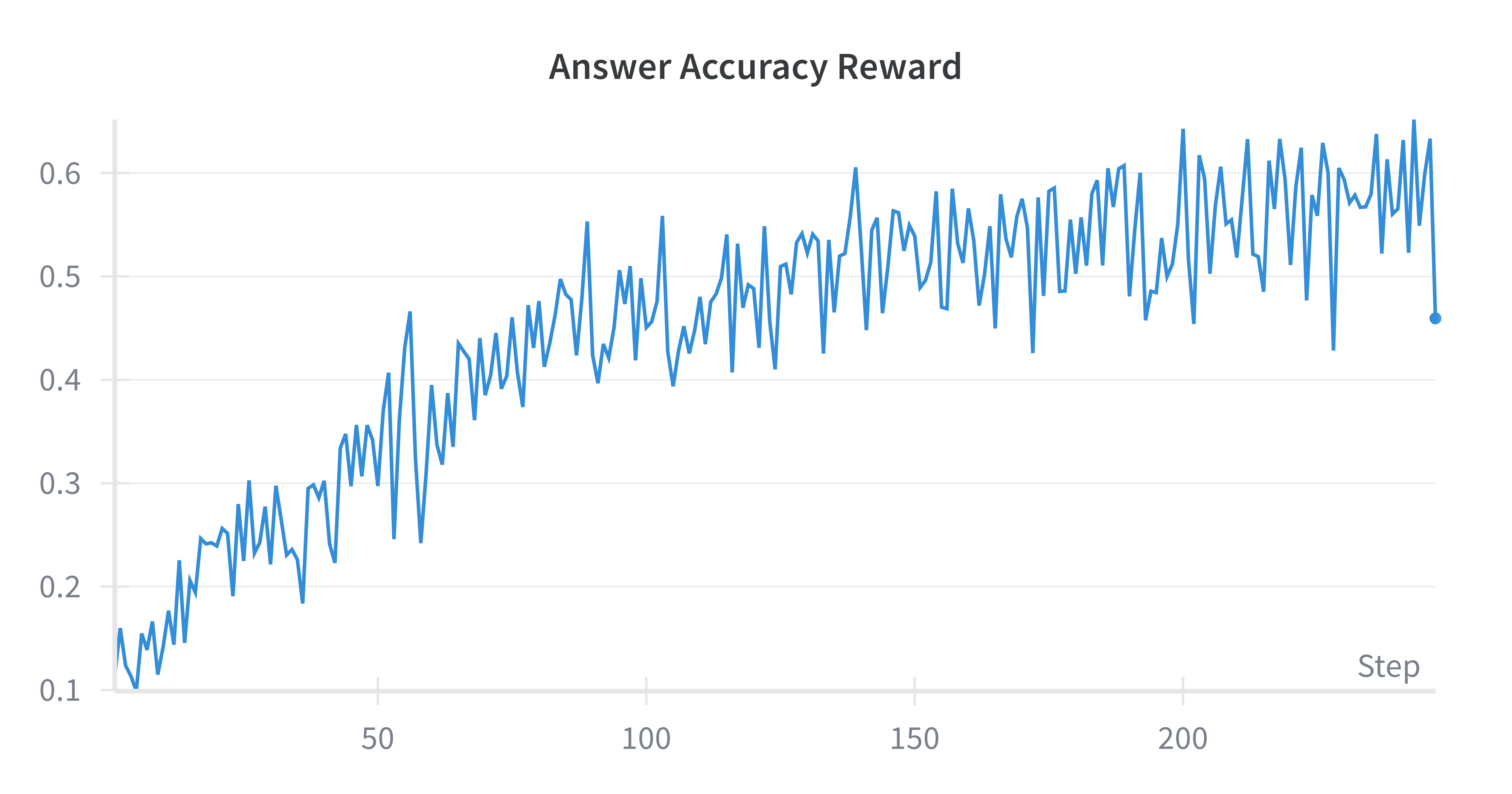}
    \end{minipage}
    \hfill
    \begin{minipage}{0.45\textwidth}
        \centering
        Answer Accuracy Reward \\
    \includegraphics[trim={0 3cm 0 10cm}, clip, width=0.84\linewidth]{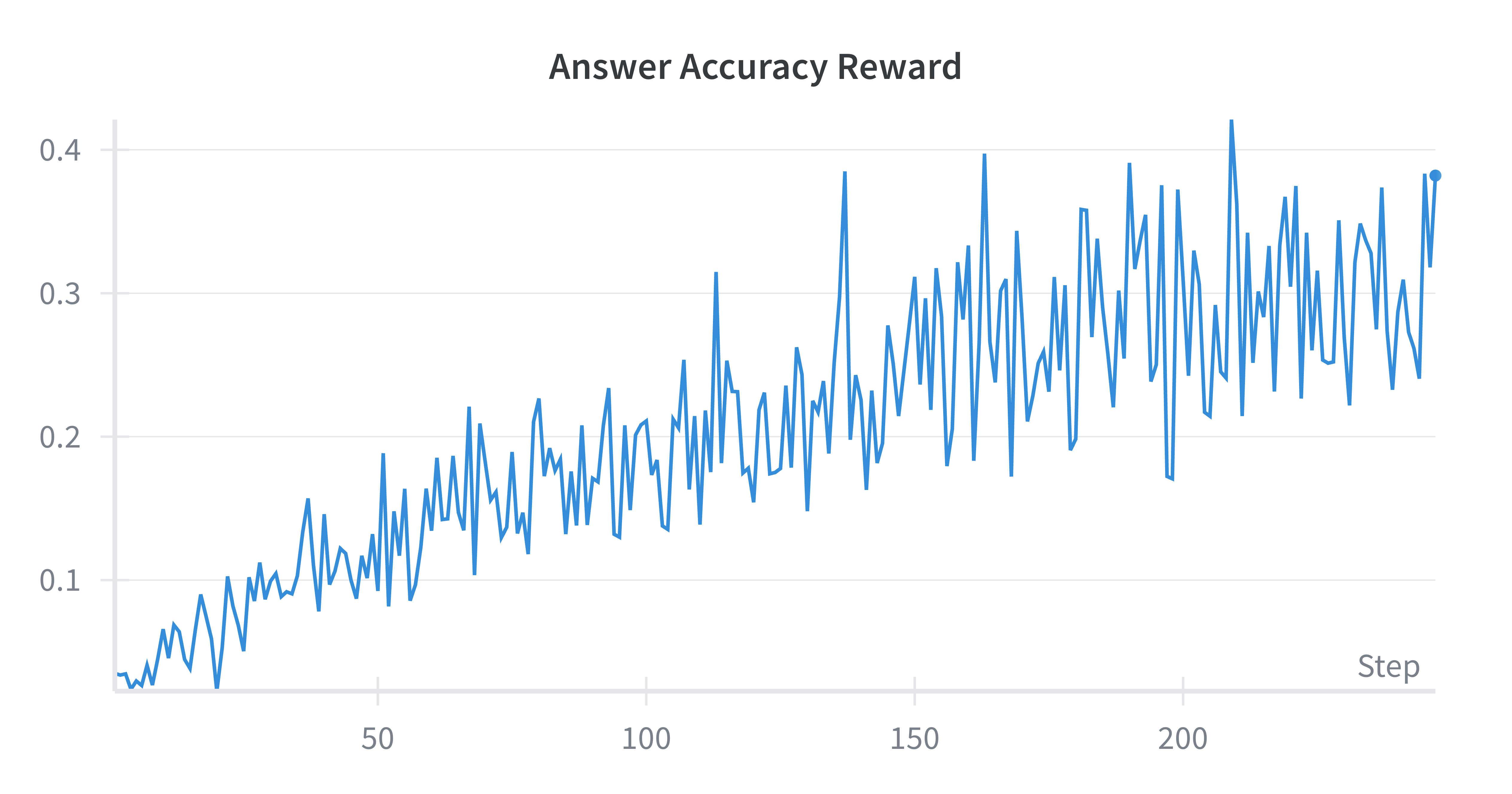}
    \end{minipage}
    \vspace{1.5mm}
    \begin{minipage}{0.45\textwidth}
        \centering
        Subtask Format Reward \\
    \includegraphics[trim={0 3cm 0 10cm}, clip, width=0.84\linewidth]{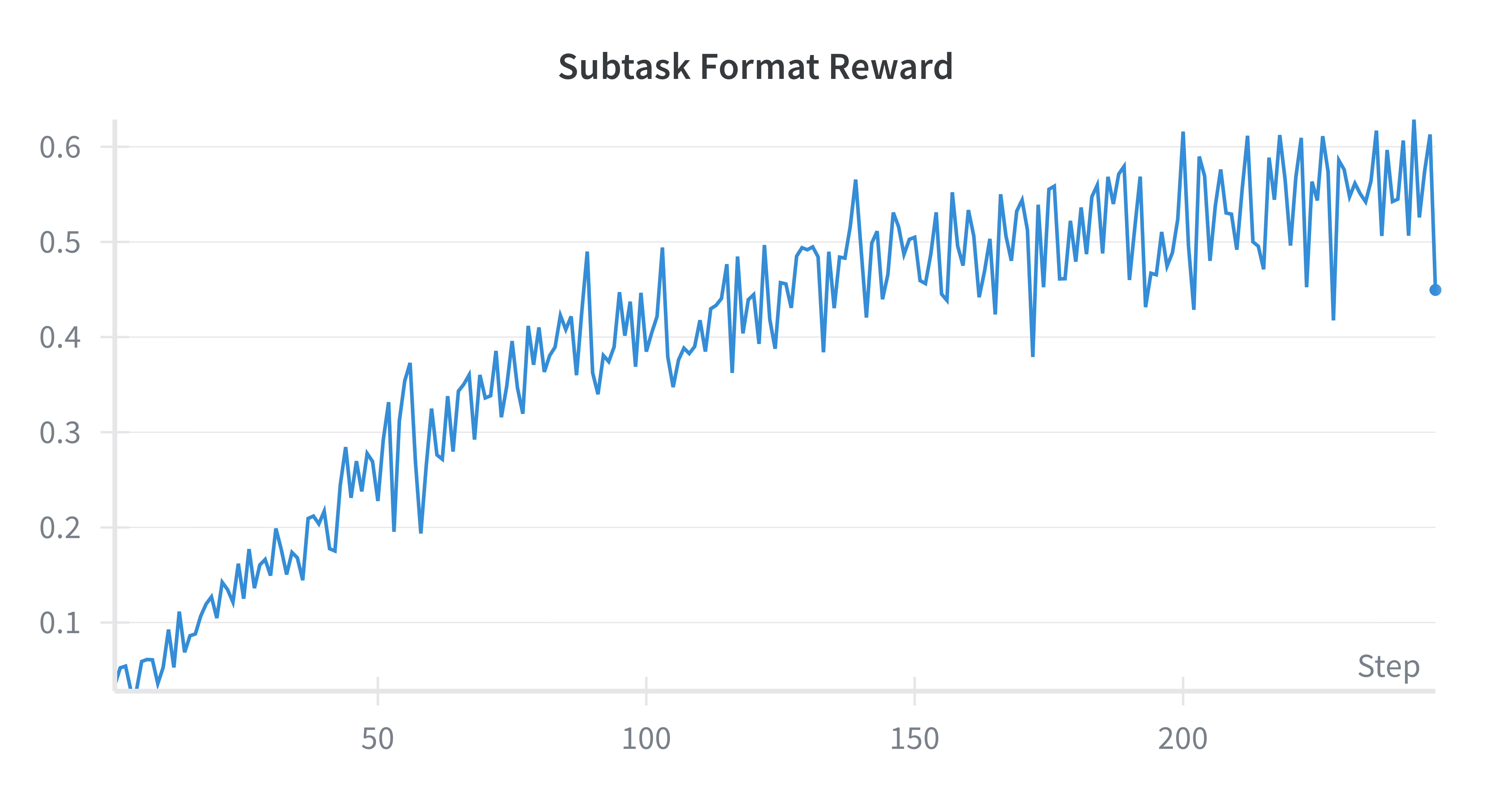}
    \end{minipage}
    \hfill
    \begin{minipage}{0.45\textwidth}
        \centering
        Subtask Format Reward \\
    \includegraphics[trim={0 3cm 0 10cm}, clip, width=0.84\linewidth]{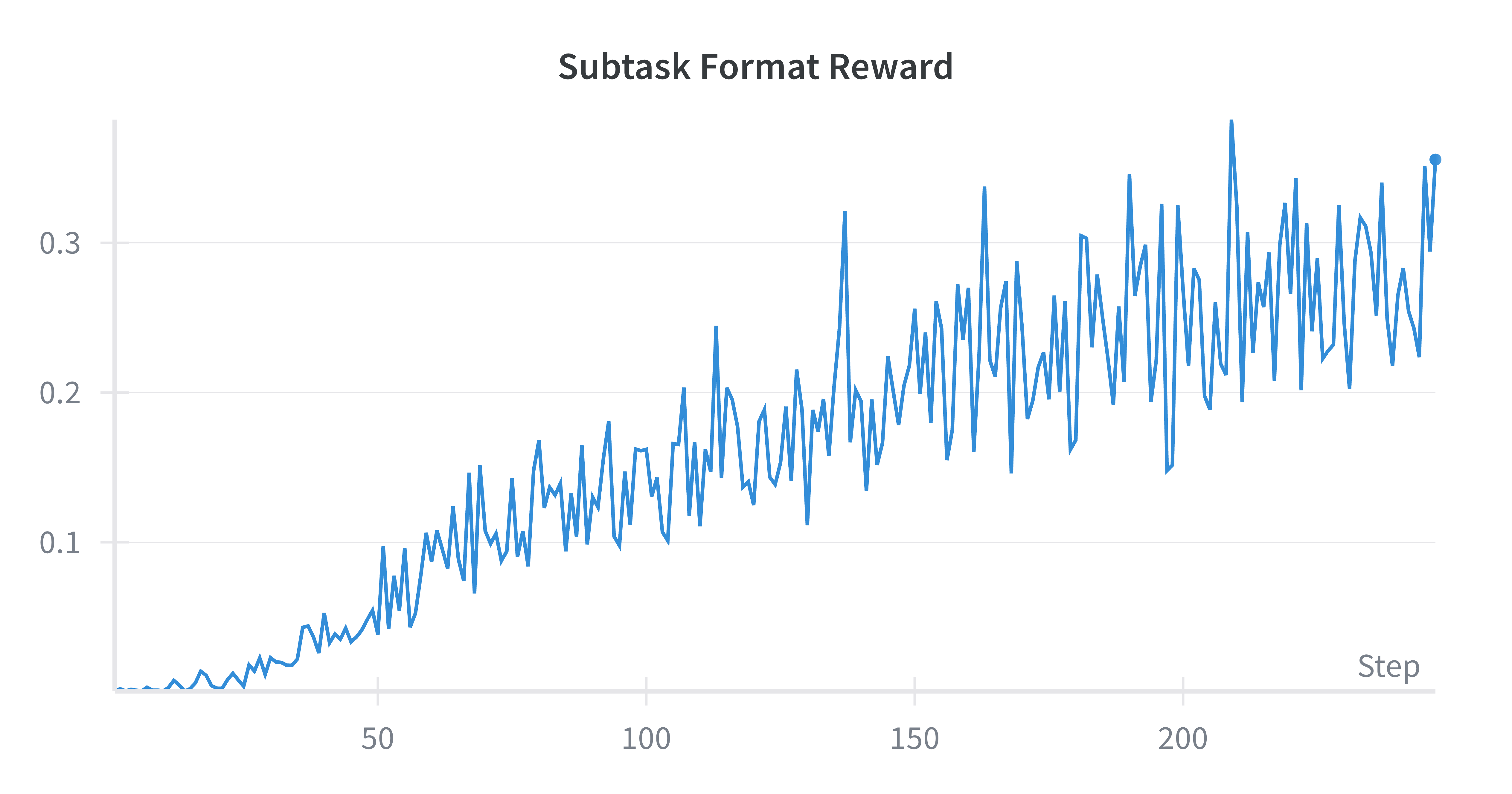}
    \end{minipage}
    \begin{minipage}{0.45\textwidth}
        \centering
        \textbf{(a) Segmentation Task}
    \end{minipage}
    \hfill
    \begin{minipage}{0.45\textwidth}
        \centering
        \textbf{(b) Counting Task}
    \end{minipage}
    \caption{Reward learning curves during training on segmentation (left) and counting (right). From top to bottom, the rows show total reward, reasoning-format reward, answer-accuracy reward, and subtask-format reward. The reasoning-format reward saturates early, while the answer-accuracy and subtask-format rewards continue to improve.}
    \label{fig:grpo_learning_curves_no_pkg}
\end{figure*}

Here we provide learning curves showing the progression of reasoning format reward, answer accuracy reward and subtask format reward during RL training.
As shown in Figure~\ref{fig:grpo_learning_curves_no_pkg}, 
the reasoning-format reward saturates quickly: the model learns to produce well-formed reasoning chains early in training, 
after which this component contributes little additional signal. 
In contrast, the answer-accuracy reward and the subtask-format reward keep increasing steadily throughout training, 
so together they continue to drive effective learning, with the model improving by generating well-formed subtasks that lead to correct answers.

\subsection{Computational Cost Analysis}
\begin{table}[ht]
    \centering
    \setlength{\aboverulesep}{0pt}
    \setlength{\belowrulesep}{0pt}
    \caption{Per-step training cost. Step time is measured on 8 NVIDIA A6000 GPUs with batch size 16 and GRPO group size 8.}
    \label{tab:cost_analysis}
    \renewcommand{\arraystretch}{1.1}
    \setlength{\tabcolsep}{18pt}
    \scalebox{0.8}{
        \begin{tabular}{l|ccc}
        \toprule
         & SFT & VCoT (RL) & TARS \\
        \midrule
        Step Time (s) & 8.23 & 100.04 & 101.94 \\
        \bottomrule
    \end{tabular}
    }
\end{table}
We provide a step-time comparison during training in Table~\ref{tab:cost_analysis}.
SFT is a single supervised pass, whereas VCoT (RL) and TARS both generate 8 rollouts per input under GRPO and are therefore slower (8.23s vs.\ 100.04s and 101.94s per step). 
Relative to free-form VCoT (RL), TARS improves cross-task transfer at negligible extra cost.

\subsection{Inference computation}

We conducted inference computation analysis with four A5000 GPUs and results are provided in Table~\ref{tab:inference_computation}. 
On CountBench, SFT, VCoT, and TARS generate 6.1, 74.8, and 289.8 tokens on average, 
requiring 0.11, 0.29, and 1.18 effective wall-clock seconds per query, respectively. 
TARS decomposes the reasoning process by enumerating a sequence of subtasks, which naturally results in longer reasoning chains.
\begin{table}[!htbp]
    \centering
    \setlength{\aboverulesep}{0pt}
    \setlength{\belowrulesep}{0pt}
    \caption{Inference computation analysis on 4 A5000 GPUs.}
    \label{tab:inference_computation}
    \renewcommand{\arraystretch}{1.1}
    \setlength{\tabcolsep}{22pt}
    \scalebox{0.8}{
    \begin{tabular}{c|c|c}
            \toprule
            Method & output tokens & wall-time / query \\
            \midrule
            SFT & 6.06 & 0.114s \\
            VCoT & 74.78 & 0.291s \\
            TARS & 289.76 & 1.179s \\
            \bottomrule
    \end{tabular}
    }
\end{table}

\section{Discussion}

\subsection{Scope and Limits of the Subtask Library}
\label{sec:scope_limits}

\begin{figure*}[htbp]
    \centering
    \begin{subfigure}{\textwidth}
        \centering
        \includegraphics[width=\linewidth]{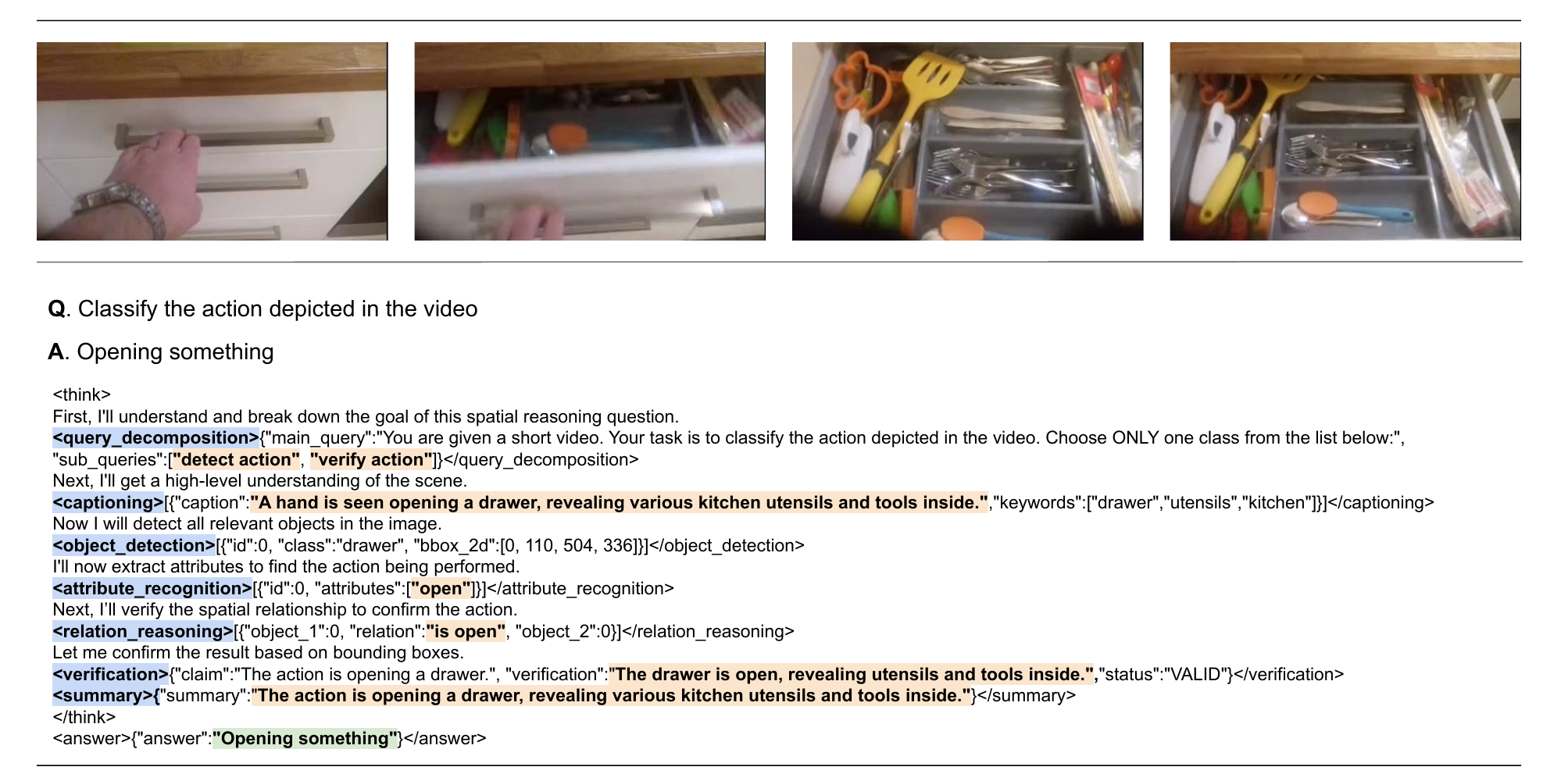}
        \caption{Success case.}
        \label{fig:success_examples_sthsthv2}
    \end{subfigure}
    \vspace{1mm}
    \begin{subfigure}{\textwidth}
        \centering
        \includegraphics[width=\linewidth]{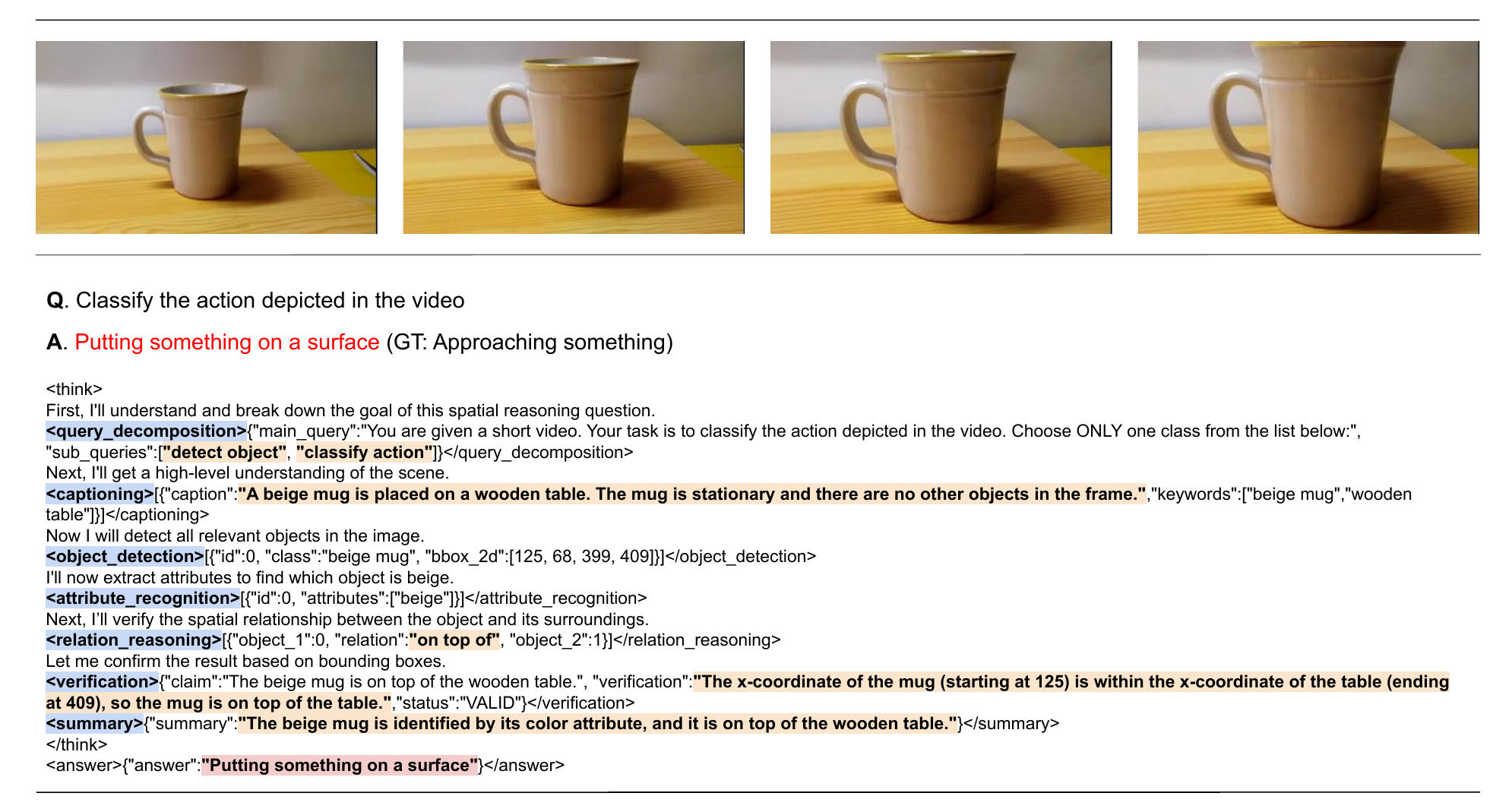}
        \caption{Failure case.}
        \label{fig:failure_examples_sthsthv2}
    \end{subfigure}
    \caption{Scope of the subtask library. We illustrate the range of the current subtasks with two qualitative examples,
    sampled from Something-Something V2~\citep{goyal2017something}.
    (a) ``Opening something'' is handled by composing object detection, attribute recognition, and relation reasoning. 
    (b) ``Approaching something'' depends on temporal dynamics not covered by the current subtasks, and is predicted as ``Putting something on a surface''.}
    \label{fig:sthsthv2_boundary}
\end{figure*}

To characterize the scope of the manual subtask library, 
we qualitatively probe inputs from an action-recognition task, outside our benchmarks.
Figure~\ref{fig:sthsthv2_boundary} shows a success and a failure example. 
The current library does not cover the full range of subtasks across vision-language tasks, 
which motivates extending the subtask set in future work.

\subsection{Future directions}

\paragraph{Limitations.}
Our current framework uses a predefined subtask library to make intermediate reasoning parseable, automatically rewardable, and auditable without human-written traces.
While this fixed vocabulary provides a controlled interface for studying subtask assembly, 
inputs or tasks that require other visual operations beyond this set, such as temporal dynamics, are not handled, as discussed in Section~\ref{sec:scope_limits}.

\paragraph{Extensions.}
The typed, format-verifiable interface makes it easy to extend the library with operations that are central to modern VQA and MLLMs, such as text reading (OCR), depth or 3D estimation, as well as temporal operations for video. 
Each new operation can be added under the same schema-based reward with the same training procedure. 

Instead of relying on a hand-specified set, the library itself could be discovered, merged, or adapted automatically while preserving the same training interface.
 
Rather than simply generating outputs greedily, future systems could treat typed, format-checkable subtasks as decision points in a search process, enabling planning algorithms such as Monte Carlo Tree Search or Tree of Thoughts~\citep{yao2023tree, long2023large}.
This could let the model explore alternative decompositions while using schema validity and final-answer feedback to prune poor trajectories, without requiring human-written reasoning traces.
